\documentclass{article} 
\usepackage{iclr2027_conference,times}

\usepackage{amsmath,amsfonts,bm}

\def\eqref#1{equation~\ref{#1}}

\def\1{\bm{1}}

\DeclareMathAlphabet{\mathsfit}{\encodingdefault}{\sfdefault}{m}{sl}
\SetMathAlphabet{\mathsfit}{bold}{\encodingdefault}{\sfdefault}{bx}{n}

\usepackage{hyperref}
\usepackage{url}

\usepackage{enumitem}
\usepackage{graphicx}
\usepackage{subcaption}
\usepackage{wrapfig}
\usepackage{booktabs}
\usepackage{tabularx}

\usepackage{amsmath,amssymb}
\usepackage{xcolor}

\usepackage{tikz}
\usepackage{multirow}

\usetikzlibrary{arrows.meta,calc,positioning}

\definecolor{fix}{rgb}{0,0.0,0.0}

\title{Unifying Latent Denoiser with Decoder Makes Robust Image Generation}

\author{Lu Wang, \ Tianren Ma, \ Mu Zhang, \ Qixiang Ye\thanks{Corresponding author.}\\
University of Chinese Academy of Sciences\\
{\tt\small wanglu243@mails.ucas.ac.cn \ qxye@ucas.ac.cn}
}

\definecolor{backbonegreen}{HTML}{B7DEA9}
\definecolor{denoiseblue}{HTML}{83C5E3}
\definecolor{decodepeach}{HTML}{F2BEA0}
\definecolor{ink}{HTML}{202733}
\definecolor{rulegray}{HTML}{5D6673}

\tikzset{
  >=Latex,
  panel title/.style={
    font=\small,
    text=ink,
    align=center
  },
  block/.style={
    draw=none,
    minimum height=1.05cm,
    minimum width=1.6cm,
    align=center,
    font=\small\bf,
    text=ink,
    inner sep=5pt
  },
  backbone/.style={
    block,
    minimum height=2.5cm,
    minimum width=1.6cm,
    fill=backbonegreen,
    rounded corners=1.5pt
  },
  denoise/.style={
    block,
    fill=denoiseblue,
    rounded corners=1.5pt
  },
  decode/.style={
    block,
    fill=decodepeach,
    rounded corners=1.5pt
  },
  conn/.style={
    -Latex,
    line width=0.85pt,
    draw=ink
  },
  aux/.style={
    font=\small,
    text=ink
  },
  mathlbl/.style={
    font=\small,
    text=ink
  },
  smallmath/.style={
    font=\small,
    text=ink
  }
}

\iclrfinalcopy 
\begin{document}

\maketitle
\begin{abstract}
Despite the substantial progress of latent diffusion models, the gap between generated latents and those encoded from real data remains, posing a fundamental tension between reconstruction fidelity and generative modeling. 
In this study, we explore a simple-yet-effective approach that jointly learns denoising and image reconstruction from encoded image latents, termed the \textbf{D}enoise-decode \textbf{J}oint \textbf{T}ransformer (\textbf{DJT}).
During training, the denoising and reconstruction objectives shape the shared backbone together, while each task-specific head specializes in its corresponding task. 
At inference time, the model acts like a recursive transformer: it first operates as a denoiser to iteratively produce a final latent sample and then as a decoder to map the latent into an image. 
Experiments on ImageNet show that DJT-XL achieves gFID=\textbf{0.97}, with \textbf{30\%} less parameters than the counterpart pipeline.
Representation analysis further shows that the joint training strategy strengthens the alignment between denoising and decoding representations and improves their functional compatibility.
The code and models are publicly available at \url{https://djt-gen.github.io/}.
\end{abstract}

\begin{figure}[h]
    \centering
    \begin{subfigure}[t]{0.57\textwidth}
        \centering
        \includegraphics[width=\linewidth]{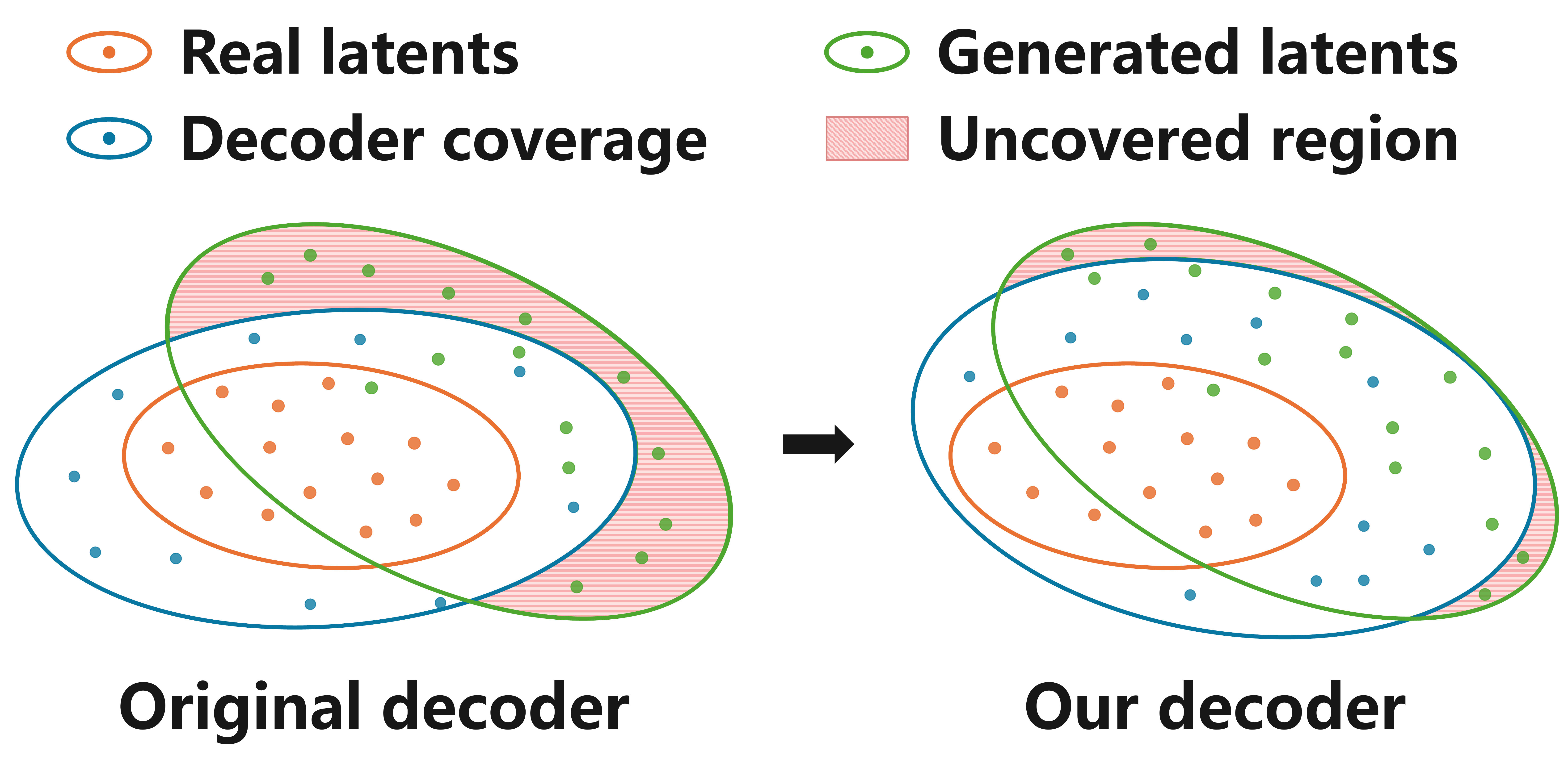}
        \caption{Train--test mismatch.}
        \label{fig:distribution_shift}
    \end{subfigure}
    \hfill
    \begin{subfigure}[t]{0.4\textwidth}
        \centering
        \includegraphics[width=\linewidth]{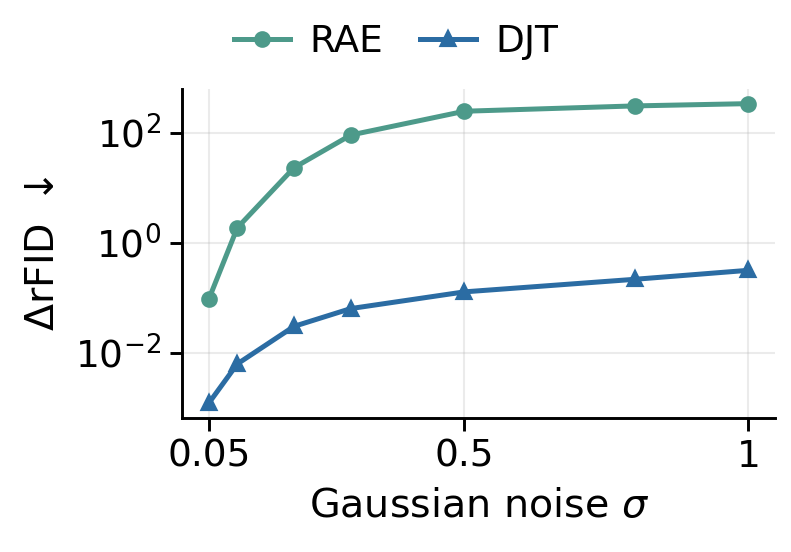}
        \caption{Robustness to distribution shift.}
        \label{fig:noise_delta_rfid}
    \end{subfigure}
    \caption{\textbf{Train-test mismatch in decoding, and robustness comparison to latent perturbation.} (a) Illustration of the mismatch between encoded and generated latents. Our decoder (DJT) has broader decoding coverage than the original decoder (RAE), as evidenced in (b): across all noise perturbation levels, DJT exhibits substantially smaller degradation than RAE. $\sigma$ controls the noise stength, and $\Delta\mathrm{rFID}=\mathrm{rFID}(\sigma)-\mathrm{rFID}(0)$.}
    \label{fig:mismatch}
\end{figure}

\section{Introduction}
\label{sec:Intro}
Latent diffusion has become the dominant paradigm for image generation by moving the generative process from pixels to a compact latent space~\citep{DDPM,LDM,DiT}. However, aggressive compression commonly used in low-dimensional variational autoencoders (VAEs)~\citep{VAE} limits its information capacity and semantic quality~\citep{tongBLM2026}. Representational autoencoders (RAEs)~\citep{RAE} propose to pair pretrained vision foundation models, such as DINOv2~\citep{DINOv2}, with learned decoders and demonstrate strong generation performance in these high-capacity semantic spaces. 

Nevertheless, RAE's deterministic encoder comes with a price: unlike VAEs, it does not expose the decoder to stochastic variations during training~\citep{deltaVAE,NVAE,RAE}, reducing its robustness to latent perturbations. RAE mitigates this with an additive Gaussian noise augmentation. However, its much higher-dimensional latent space is harder to model~\citep{JiT,maDRAERepresentationAutoencoder2026}, leading to a substantial distribution gap than in VAEs, as shown in Table~\ref{tab:distribution_gap}. This larger gap places greater demands on the decoder~\citep{givt}, contributing to the much heavier decoder than VAE's (415M vs.\ 49M vs.\ 41M).
\footnote{\color{fix} Parameter computed: 415M for RAE Dec-XL, 49M for SD-VAE decoder and 41M for VA-VAE decoder.}

\begin{table}[h]
    \caption{\textbf{Distribution gap between generated and real (encoded) latents.} Latent-FD is the Fr\'echet distance between the two sets of latents. Latent-FD/\(D\) reports Latent-FD normalized by the channel dimension \(D\) to account for differences in dimensionality. C2ST \citep{C2ST} is the test accuracy of a discriminator trained to classify a latent as generated or real, for which $50\%$ means the two sets are indistinguishable. 
    More details about these metrics are provided in Appendix~\ref{app:distribution_gap_metrics}.}
    \label{tab:distribution_gap}
    \centering
    \color{fix}
    \begin{tabular}{lccc}
        \toprule
        Latent space & Latent-FD $\downarrow$ & Latent-FD/$D$ $\downarrow$ & C2ST acc.\ $\downarrow$ \\
        \midrule
        SD-VAE $_{(32{\times}32{\times}4)}$  & 0.000132 & $3.30\times10^{-5}$ & 57.23\% \\
        VA-VAE $_{(16{\times}16{\times}32)}$  & 0.00299 & $9.36\times10^{-5}$ & 60.30\% \\
        DINOv2 $_{(16{\times}16{\times}768)}$ & 2.033   & $2.65\times10^{-3}$ & 85.22\% \\
        \bottomrule
    \end{tabular}
\end{table}

This motivates us to reconsider the functionality of denoiser and decoder when the image latent is \textit{pre-acquired}. The decoder translates noise-augmented latents into images, while the denoiser predicts the denoising velocity from the noised latent. Training them requires similar stochastic noise injection, and most of the layers might be extracting information of high similarity. A natural question arises: \textit{Can latent denoising and image reconstruction be learned  jointly?}

The answer is promisingly positive. By comparing the layer-wise representational similarity between the RAE's independently trained decoder and denoiser, we observe that the reconstruction and generative tasks share considerable intermediate structure, showing the potential of unification with minimal training and inference overhead. Nevertheless, a simple stitching and recursive calculation of reconstructive and generative objectives leads to deteriorated performance, indicating that the architecture needs to be crafted wisely.

In pursuit of an elegantly unified generative model for representational latents, we propose \textbf{DJT} (\textbf{D}enoise-decode \textbf{J}oint \textbf{T}ransformer), where the denoiser and decoder share the backbone, and branch into two shallow task-specific heads for velocity prediction and image reconstruction, respectively. During training, the denoising and reconstruction objectives are assigned inside each mini-batch, and jointly optimize the shared backbone. At inference time, the same backbone is reused for both stages: it first operates with the denoising head to iteratively produce a final latent sample, and then with the reconstruction head to map that latent to an image.

Experiments on ImageNet demonstrate that the proposed unified model achieves state-of-the-art \textbf{0.97} gFID. It can also save up to \textbf{30\%} parameters. Through detailed analyzes, we validate that jointly learning the two stages does more than provide a parameter-sharing architecture: it reshapes the representations used by the generative pipeline and yields significantly better decoder robustness to the imperfect latents encountered at inference time. Extended results on VAE space also show that the unified design can be effectively utilized beyond representational latents, improving generation quality while substantially reducing decoding computation.

\section{Related Work}

\paragraph{Representations for latent diffusion.}
Latent diffusion models reduce generation costs by operating in compact spaces defined by pretrained autoencoders~\citep{LDM}.
Subsequent work improves the trade-off between compression efficiency and reconstruction fidelity~\citep{DC-AE,SoftVQ-VAE}.
However, ~\citet{VA-VAE} shows that reconstruction quality alone does not ensure that latents are easy to model. DC-AE 1.5~\citep{DC-AE-1p5} further addresses this tension with a structured latent space and augmented diffusion training. Equivariance-based methods promote consistency between corresponding image and latent transformations, improving transformation robustness and latent-space learnability~\citep{AF-LDM,EQ-VAE,Scale-Equivariance}.
Another direction incorporates pretrained visual representations.
VA-VAE~\citep{VA-VAE} aligns VAE latents with features from vision foundation models, whereas RAE~\citep{RAE} uses frozen pretrained vision encoders to map images into high-dimensional semantic representations that serve directly as the diffusion latent space.
LV-RAE~\citep{LV-RAE} supplements these representations with low-level information, and PAE~\citep{PAE} explicitly regularizes latent spatial structure, continuity, and semantics.

\paragraph{Diffusion transformers and joint modeling.}
DiT~\citep{DiT} replaces the convolutional U-Net architecture~\citep{DDPM,ScoreSDE} with a transformer backbone.
LightningDiT~\citep{VA-VAE} improves its architecture and training recipe, while DDT~\citep{DDT} separates semantic encoding from velocity decoding within the denoiser.
Beyond denoiser design, REPA-E~\citep{REPE-E} utilizes the representation-alignment objective of REPA~\citep{REPA} to jointly tune a pretrained VAE and diffusion model.
Unified Latents~\citep{Unified-Latents} jointly learns an encoder, a diffusion prior, and a diffusion decoder, followed by training a separate generative model on the frozen latents, and UNITE~\citep{UNITE} uses a shared backbone for image encoding and latent denoising.
In language generation, ELF~\citep{ELF} projects discrete indices into embeddings and uses a shared network between continuous denoising and discrete decoding. We further discuss the distinctions between ELF and our approach in Appendix~\ref{distinction}.

\section{Motivating Joint Denoising and Decoding}
\label{sec:representation_analysis}

\paragraph{Separately trained denoisers and decoders learn similar representations. }In RAE~\citep{RAE}, the denoiser and decoder are usually independently trained for velocity prediction and image reconstruction. Despite being optimized for different objectives with or without conditioning, they operate on the same latent space. Inspired by prior work on comparing neural representations~\citep{SVCCA,PWCCA,CKA,Platonic}, we compute layer-wise unbiased centered kernel alignment (unbiased CKA)~\citep{UnbiasedCKA} between the denoiser and decoder on $10{,}000$ ImageNet validation images. Specifically, for each image, we collect the outputs of the denoiser's 12 backbone layers when denoising a corrupted latent and the decoder's 12 layers when decoding its clean counterpart, excluding the denoiser's output head. We then compute the unbiased CKA between the outputs of corresponding layers using all sampled images and average the resulting scores across noise timesteps. To control for trivial similarity arising from shared input or chance, we include random-initialization and sample-permutation baselines. 

\begin{wrapfigure}[14]{r}{0.38\textwidth}
    \vspace{-\intextsep}
    \centering
    \includegraphics[width=0.38\textwidth]{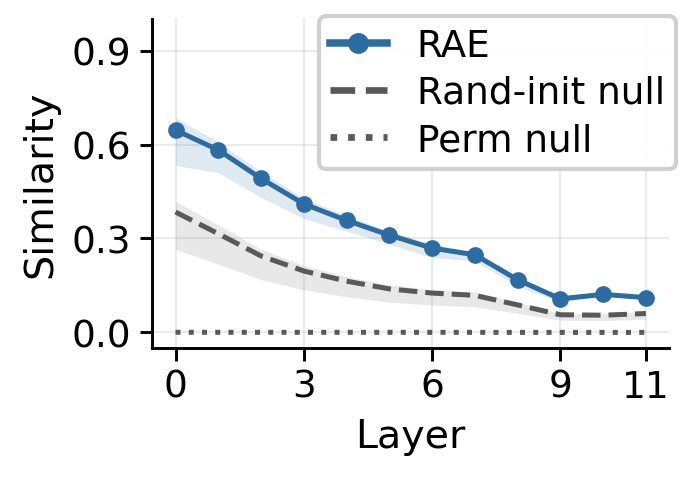}
    \caption{Unbiased CKA between the independently trained RAE denoiser and decoder.}
    \label{fig:rae_unbiased_cka}
\end{wrapfigure}

Figure~\ref{fig:rae_unbiased_cka} shows a clear depth-dependent pattern. The denoiser and decoder exhibit substantial representational alignment in early layers, while the similarity progressively decreases with depth. Furthermore, the observed alignment remains above both random-initialization and sample-permutation baselines throughout the network. Mutual $k$NN, CKNNA~\citep{Platonic}, and biased CKA exhibit qualitatively similar depth-dependent trends (Appendix~\ref{app:similarity_metrics}).

The substantial alignment between independently trained denoisers and decoders suggests that the two tasks may not require entirely separate feature-processing pipelines, motivating a shared backbone with task-specific branches. Representational similarity alone, however, does not establish how much of the network can be shared or where the branches should begin. We examine the choice of branch point empirically in Section~\ref{Experiments}.

\paragraph{Optimizing the shared representation.} Representational similarity does not imply direct reusability. We freeze the denoiser and only train an attached lightweight head consisting of two transformer blocks followed by a pixel output layer. As shown in Table~\ref{tab:rae_stitch}, this variant (denoted as Stitched Decoder) performs poorly in reconstruction, achieving an rFID of $7.17$ compared with $0.58$ for the independently trained RAE decoder (denoted as RAE Dec-B). Thus, although the two networks learn similar representations, the frozen denoiser features are not directly suitable for high-quality reconstruction with only a lightweight decoding branch, which suggests that the backbone itself needs to adapt to the reconstruction objective. 

\begin{wraptable}{r}{0.5\textwidth}
    \vspace{-\intextsep}
    \centering
    \caption{Reconstruction and decoding quality under different optimization strategies. rFID denotes FID~\citep{heusel2017gans} computed between original and reconstructed images.}
    \label{tab:rae_stitch}
    \begin{tabular}{lcc}
        \toprule
        Model  & rFID $\downarrow$ & gFID $\downarrow$ \\
        \midrule
        RAE Dec-B  & 0.58 & 7.41 \\
        Stitched Decoder  & 7.17 & 15.36 \\
        Optimized Jointly  & 0.77 & 4.75 \\
        \bottomrule
    \end{tabular}
\end{wraptable}

We explore another variant by unfreezing the denoiser and optimize the entire model, denoted as Optimized Jointly. Joint training reduces rFID to $0.77$, approaching the reconstruction quality of the independently trained RAE decoder. It also substantially improves gFID from $15.36$ to $4.75$, surpassing the RAE Dec-B baseline. Note that in this setting, although attached to the denoiser backbone, the entire parameter and Gflops used for reconstruction is $\sim\textbf{50\%}$ smaller than RAE's standalone decoder (48M 9.4 Gflops vs. 86M 22.2 Gflops). The gFID reported in Table~\ref{tab:rae_stitch} is computed by decoding latents generated by \textbf{the same frozen RAE denoiser} for all variants, and therefore reflects the ability of decoders to handle generated latents. 

Together, these results suggest that representational similarity makes backbone sharing plausible, but effective sharing requires the backbone to adapt to both tasks. This motivates our shared-backbone design, as introduced in the next section.

\section{Method}\label{gen_inst}

\paragraph{Notation.}

Let $\boldsymbol{x}\sim p_{\text{data}}$ denote the image data, and $\boldsymbol{z}$ as its corresponding latent. $\boldsymbol{\epsilon} \sim p_{\text{noise}}(\boldsymbol{\epsilon})$ as a noise vector, and $t \sim \mathcal{T}$ as a timestep distributed in range $[0,1]$. We construct the noised latent as 
\begin{equation}
    \boldsymbol{z}_t = (1-t)\boldsymbol{z} + t\boldsymbol{\epsilon},
\end{equation}
which denotes $\boldsymbol{z}_0$ as the clean latent, and $\boldsymbol{z}_1$ as the fully noised one. Following the practice of flow matching~\citep{FlowMatching,SiT}, we define the velocity $\boldsymbol{v}$ as as the time-derivative of $\boldsymbol{z}_t$:
\begin{equation}
    \boldsymbol{v} = \frac{d\boldsymbol{z}_t}{dt}=\boldsymbol{\epsilon}-\boldsymbol{z}.
\end{equation}

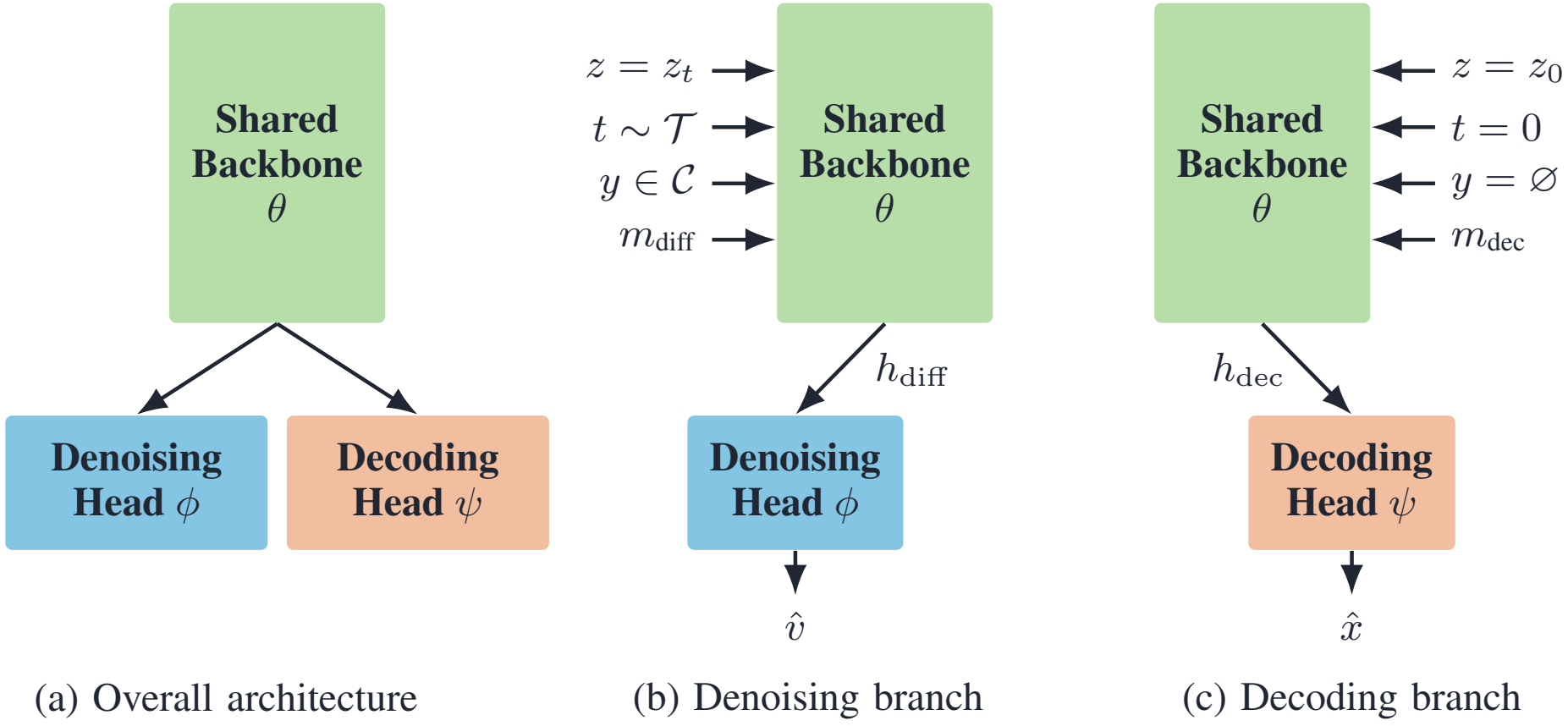
\begin{figure}[t!]
    \centering
    \begin{tikzpicture}[x=1cm,y=1cm]

\def\yback{3.85}      
\def\ybranch{1.35}    
\def\ypanel{-0.35}    
\def\xA{1.0}          
\def\xB{5.75}         
\def\xC{9.40}        

\node[backbone] (Aback) at (\xA,\yback) {Shared\\Backbone\\$\theta$};
\node[denoise, minimum width=2.05cm] (Adn) at ($(\xA-1.10,\ybranch)$) {Denoising\\Head $\phi$};
\node[decode, minimum width=2.05cm]  (Adec) at ($(\xA+1.10,\ybranch)$) {Decoding\\Head $\psi$};

\draw[conn] (Aback.south) -- (Adn.north);
\draw[conn] (Aback.south) -- (Adec.north);

\node[panel title, text width=4.4cm] at ($(\xA-0.4,\ypanel)$) {(a) Overall architecture};

\node[backbone] (Bback) at (\xB,\yback) {Shared\\Backbone\\$\theta$};
\node[denoise] (Bdn) at ($(\xB-0.7,\ybranch)$) {Denoising\\Head $\phi$};

\draw[conn] (Bback.south) -- node[aux, midway, anchor=west, xshift=4pt] {$h_{\mathrm{diff}}$} (Bdn.north);


\node[mathlbl, anchor=east] (Bzt) at ($(Bback.west)+(-0.5,0.72)$) {$z=z_t$};
\draw[conn] (Bzt.east) -- ($(Bback.west)+(0,0.72)$);

\node[mathlbl, anchor=east] (Bt) at ($(Bback.west)+(-0.5,0.28)$) {$t\sim\mathcal{T}$};
\draw[conn] (Bt.east) -- ($(Bback.west)+(0,0.28)$);

\node[mathlbl, anchor=east] (By) at ($(Bback.west)+(-0.5,-0.16)$) {$y\in \mathcal{C}$};
\draw[conn] (By.east) -- ($(Bback.west)+(0,-0.16)$);

\node[mathlbl, anchor=east] (Bmode) at ($(Bback.west)+(-0.5,-0.60)$) {$m_{\text{diff}}$};
\draw[conn] (Bmode.east) -- ($(Bback.west)+(0,-0.60)$);

\node[mathlbl, anchor=north] (Bvt) at ($(Bdn.south)+(0,-0.35)$) {$\hat v$};
\draw[conn] (Bdn.south) -- (Bvt.north);

\node[panel title, text width=4.4cm] at ($(\xB-0.6,\ypanel)$) {(b) Denoising branch};

\node[backbone] (Cback) at ($(\xC-0.7,\yback)$) {Shared\\Backbone\\$\theta$};
\node[decode]  (Cdec) at ($(\xC,\ybranch)$) {Decoding\\Head $\psi$};

\draw[conn] (Cback.south) -- node[aux, midway, anchor=east, xshift=-1pt] {$h_{\mathrm{dec}}$} (Cdec.north);

\node[mathlbl, anchor=west] (Cz0) at ($(Cback.east)+(0.5,0.72)$) {$z=z_0$};
\draw[conn] (Cz0.west) -- ($(Cback.east)+(0,0.72)$);

\node[mathlbl, anchor=west] (Ct) at ($(Cback.east)+(0.5,0.28)$) {$t=0$};
\draw[conn] (Ct.west) -- ($(Cback.east)+(0,0.28)$);

\node[mathlbl, anchor=west] (Cy) at ($(Cback.east)+(0.5,-0.16)$) {$y=\varnothing$};
\draw[conn] (Cy.west) -- ($(Cback.east)+(0,-0.16)$);

\node[mathlbl, anchor=west] (Cmode) at ($(Cback.east)+(0.5,-0.60)$) {$m_{\text{dec}}$};
\draw[conn] (Cmode.west) -- ($(Cback.east)+(0,-0.60)$);

\node[mathlbl, anchor=north] (Cxhat) at ($(Cdec.south)+(0,-0.35)$) {$\hat{x}$};
\draw[conn] (Cdec.south) -- (Cxhat.north);

\node[panel title, text width=4.4cm] at (\xC,\ypanel) {(c) Decoding branch};

\end{tikzpicture}
    \caption{\textbf{Overview of DJT.} (a) Our unified architecture contains a shared backbone $\theta$ and two task-specific heads, $\phi$ and $\psi$, to support latent denoising and image reconstruction simultaneously. (b) In denoising mode, the backbone processes a noised latent $z_t$ conditioned on timestep $t$, class label $y$, and mode token $m_{\mathrm{diff}}$, producing $h_{\mathrm{diff}}$ for velocity prediction. (c) In decoding mode, it processes a clean latent $z_0$ with $t=0$, $y=\varnothing$, and $m_{\mathrm{dec}}$, producing $h_{\mathrm{dec}}$ for image reconstruction. Both objectives jointly optimize the shared backbone. At inference, DJT first iteratively denoises a latent and then switches to decoding mode to decode the latent into an image.}
    \label{fig:architecture}
\end{figure}

Let $y \in \mathcal{C}$ denote the category, and $\varnothing$ as the null label. To allow a shared backbone to support both tasks within the same batch, we introduce a mode token ${m} \in \{{m}_{\mathrm{diff}},{m}_{\mathrm{dec}}\}$, which explicitly specifies the task being performed. 
We respectively refer to the tuple of variables $\{t,y,{m}\}$ as condition $\boldsymbol{c}_{\text{diff}}$ or $\boldsymbol{c}_{\text{dec}}$ for brevity. As illustrated in Figure~\ref{fig:architecture}, the time and category condition in $\boldsymbol{c}_{\text{dec}}$ is fixed at $t=0$ and $y=\varnothing$ , indicating that the model must reconstruct the clean image without category information.

\paragraph{Architecture.}

We use $E_\theta$, $D_\phi$, and $D_\psi$ to describe the function parameterized by $\theta$, $\phi$, and $\psi$. The backbone $\theta$ of DJT is the front portion of a DiT---a patch embedder followed by a stack of transformer blocks, which produces $h_{\text{diff}}=E_{\theta}(\boldsymbol{z}_t,\boldsymbol{c}_{\text{diff}})$. We use AdaLN-Zero~\citep{DiT} to modulate the category, time and mode conditions. The denoising head $\phi$ is of two transformer blocks, together with a linear layer to predict the velocity $\hat v=D_\phi(h_{\text{diff}},\boldsymbol{c}_{\text{diff}})$, which we also write as $v_{\theta,\phi}(\boldsymbol{z}_t,\boldsymbol{c}_{\text{diff}})$. Formally, we optimize the denoising path with
\begin{equation}
    \mathcal{L}_{\text{diff}} = \mathbb{E}_{\boldsymbol{c}_{\text{diff}},\boldsymbol{z}}\|v_{\theta,\phi}(\boldsymbol{z}_t,\boldsymbol{c}_{\text{diff}} )-\boldsymbol{v}\|_2^2.
\end{equation}

We add a decoding head in parallel while keeping the denoising path unchanged. The decoding head $\psi$ is also of two transformer blocks, together with a linear layer and pixel unshuffle operation. It takes the backbone's output hidden state $h_{\text{dec}}=E_{\theta}(\boldsymbol{z}_0,\boldsymbol{c}_{\text{dec}})$ as input and decodes it into a reconstructed image $\hat x = D_\psi(h_{\text{dec}})$.
Similarly, we can write the objective as

\begin{equation}
    \mathcal{L}_{\text{dec}}
    =
    \mathbb{E}_{\boldsymbol{c}_{\text{dec}},\boldsymbol{z}}
    \big[
    \ell_{\text{dec}}
    \big(
    x_{\theta,\psi}(\boldsymbol{z}_0,\boldsymbol{c}_{\text{dec}}),
    \boldsymbol{x}
    \big)
    \big].
\end{equation}

Following the common practice of RAE and VAEs, we instantiate $\ell_{\text{dec}}$ as a combination of the $\ell_1$, the perceptual~\citep{lpips,weberMaskBitEmbeddingfreeImage2024}, and adversarial losses~\citep{GAN2014}. See Appendix~\ref{app:details} for full details.

During training, we employ a Bernoulli router following ~\citet{ELF}, to assign each sample in a batch to one of the two tasks. Specifically, each sample is independently assigned to the reconstruction task (condition $\boldsymbol{c}_{\text{dec}}$) with probability $p$ and to the denoising task (condition $\boldsymbol{c}_{\text{diff}}$) with probability $1-p$. Every processed sample first passes through the shared backbone to produce a hidden state, and is then routed to the corresponding branch based on its mode. As a result, gradients from both objectives jointly update the shared backbone during training, with the only additional hyperparameter $p$ that determines the relative contribution of each task. 

At inference time, the denoising branch is activated to function as a denoiser, iteratively refining sampled Gaussian noise into a clean latent $\hat{\boldsymbol{z}_0}$. Formally, for the given category label $y$, we start from a noise sample $\boldsymbol{z}_{t_0}$ at $t_0=1$, discretize $[1,0]$ into $N$ timesteps and apply the update as
\begin{equation}
    \boldsymbol{z}_{t_{i+1}}=
\boldsymbol{z}_{t_i}+
(t_{i+1}-t_i)
v_{\theta,\phi}(\boldsymbol{z}_{t_i},t_i, y,{m}_{\mathrm{diff}}).
\end{equation}

The final state $\boldsymbol{z}_{t_N}$ at $t_N=0$ is then used as the generated clean latent $\hat{\boldsymbol{z}}_0$. The decoding branch then function as a decoder, mapping the generated latent into an image $\hat{\boldsymbol{x}} = x_{\theta,\psi}(\hat{\boldsymbol{z}_0},0,\varnothing,{m}_{\mathrm{dec}})$.

\section{Experiment}
\label{Experiments}
\subsection{Setup}
\paragraph{Dataset and Evaluation. }
Experiments are conducted on ImageNet~\citep{Imagenet} with $256 \times 256$ image resolution, using the ADM protocol~\citep{dhariwal2021diffusion} for training and evaluation. We use the default Euler sampler and set the number of function evaluations (NFE) as 50. We evaluate generation quality on 50,000 generated images, and report the generation Fr\'echet Inception Distance (gFID)~\citep{heusel2017gans}, Inception Score (IS)~\citep{inceptionscore}, precision, and recall~\citep{PrecRecall}.  

\paragraph{Implementation.} For the shared backbone, we use the DiT$^{\text{DH}}$ transformer, following the architecture of RAE. For the DJT-S variant, the shared backbone is of 12 blocks with hidden size 384, while the DJT-XL has 28 blocks with hidden size 1152. Then the model branches into the 2-layer denoising and decoding heads, as described in Section~\ref{gen_inst}. We train the model under \texttt{fp32} precision, set the global batch size to $1024$, and adopt a learning rate scheduler that keeps the learning rate constant for the first $40$ epochs and then decays it linearly until epoch $800$. The image encoder is frozen throughout the training process for fair comparison. More details are included in Appendix~\ref{app:details}.

\subsection{Main Result}


\begin{table}
\centering
\caption{
\textbf{Comparison of class-conditional image generation} on ImageNet
$256\times256$. Params count the unique parameters (denoiser+decoder) required by the complete generation pipeline used at inference time. 
Dim refers to the corresponding autoencoder's bottleneck dimension.  $^*$ denotes that the encoder (DINOv2) is finetuned for reconstruction.
}
\label{tab:imagenet256_main}

\scriptsize
\setlength{\tabcolsep}{1.5pt}
\renewcommand{\arraystretch}{1.05}

\resizebox{\linewidth}{!}{%
\begin{tabular}{lcccccccccccc}
\toprule

\multirow{2}{*}{\textbf{Method}}
& \multirow{2}{*}{\textbf{Params}}
& \multirow{2}{*}{\textbf{Dim}}
& \multirow{2}{*}{\textbf{Epochs}}
& \multicolumn{4}{c}{\textbf{Generation w/o guidance}}
& \multicolumn{4}{c}{\textbf{Generation w/ guidance}}
\\

\cmidrule(lr){5-8}
\cmidrule(lr){9-12}

& 
& 
& 
& gFID $\downarrow$
& IS $\uparrow$
& Prec. $\uparrow$
& Rec. $\uparrow$
& gFID $\downarrow$
& IS $\uparrow$
& Prec. $\uparrow$
& Rec. $\uparrow$
\\

\midrule


DiT~{\scriptsize\citep{DiT}}
& 675+49M
& 4 
& 1400
& 9.62
& 121.5
& 0.67
& 0.67
& 2.27
& 278.2
& 0.83
& 0.57
\\

SiT~{\scriptsize\citep{SiT}}
& 675+49M
& 4 
& 1400
& 8.61
& 131.7
& 0.68
& 0.67
& 2.06
& 270.3
& 0.82
& 0.59
\\

REPA~{\scriptsize\citep{REPA}}
& 675+49M
& 4 
& 800
& 5.78
& 158.3
& 0.70
& 0.68
& 1.29
& 306.3
& 0.79
& 0.64
\\

DDT~{\scriptsize\citep{DDT}}
& 675+49M
& 4 
& 400
& 6.27
& 154.7
& 0.68
& 0.69
& 1.26
& 310.6
& 0.79
& 0.65
\\

LightningDiT~{\scriptsize\citep{VA-VAE}}
& 675+41M
& 32 
& 800
& 2.17
& 205.6
& 0.77
& 0.65
& 1.35
& 295.3
& 0.79
& 0.65
\\

REPA-E~{\scriptsize\citep{REPE-E}}
& 675+41M
& 32 
& 800
& 1.70
& 217.3
& 0.77
& 0.66
& 1.15
& 304.0
& 0.79
& 0.66
\\

PAE$^*$~{\scriptsize\citep{PAE}}
& 675+309M
& 32 
& 800
& 1.43
& 244.8
& 0.78
& 0.66
& 1.03
& 296.9
& 0.79
& 0.67
\\

RiT~{\scriptsize\citep{RiT}}
& 676+415M
& 384 
& 800
& 1.45
& 231.6
& 0.81
& 0.62
& 1.14
& 299.7
& 0.80
& 0.63
\\



RAE~{\scriptsize\citep{RAE}}
& 839+415M
& 768 
& 800
& 1.51
& 242.9
& 0.79
& 0.63
& 1.13
& 262.6
& 0.78
& 0.67
\\

LV-RAE$^*$~{\scriptsize\citep{LV-RAE}}
& 839+415M
& 768
& 800
& 2.42
& 223.8
& 0.77
& 0.64
& 1.82
& 249.7
& 0.75
& 0.67
\\

\midrule



\textbf{DJT}
& \textbf{870M}
& 768 
& 800
& \textbf{1.29}
& 234.6
& 0.79
& 0.65
& \textbf{0.97}
& 264.7
& 0.77
& 0.66
\\

\bottomrule
\end{tabular}%
}

\end{table}

\begin{figure}[t]
    \centering
    \includegraphics[width=0.9\linewidth]{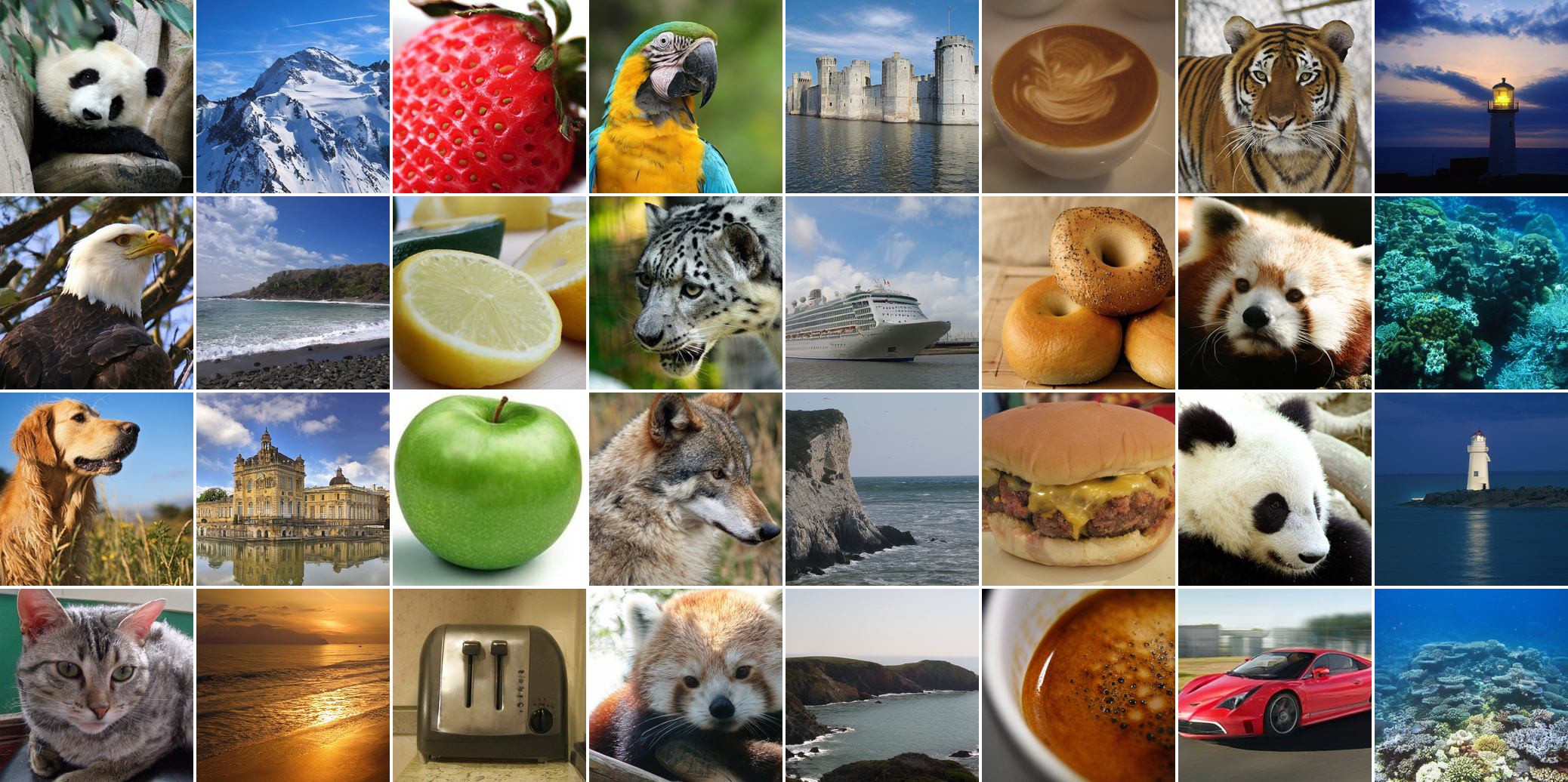}
    \caption{\textbf{Qualitative results. }Generated samples on ImageNet $256\times256$ using DJT-XL.}
    \label{fig:visualization}
\end{figure}

Table~\ref{tab:imagenet256_main} compares DJT-XL with existing methods after 800 epochs of joint training. DJT-XL achieves a gFID of \textbf{0.97} with guidance, the best result among the compared methods operating in representation latent spaces, surpassing RAE (1.13) and RiT (1.14). It also compares favorably with leading VAE-style methods: DJT-XL outperforms the end-to-end trained REPA-E (1.15) and achieves performance better than PAE (1.03), which explicitly optimizes the latent space. At the same time, it achieves the state-of-the art performance of gFID=\textbf{1.35} without guidance, surpassing all the compared methods. These results show that joint denoising and decoding can achieve competitive generation quality in a fixed, high-dimensional representation space despite the larger gap between encoded and generated latents documented in Table~\ref{tab:distribution_gap}. We provide qualitative results in Figure~\ref{fig:visualization}, and more uncurated samples in Appendix~\ref{app:samples}.

DJT-XL also offers a favorable balance between generation quality and model cost. The complete generation pipeline uses 870M unique parameters, approximately \textbf{31\%} fewer than RAE's 1,254M and \textbf{11\%} fewer than PAE's 984M. Meanwhile, DJT-XL achieves a relatively low decoding cost of 122.8 Gflops per forward pass, requiring less computation than most VAE-based methods. Higher efficiency can also be achieved by switching the decoder to smaller models such as DJT-S, which reduces the decoding calculation by more than 90\% while maintaining comparable performance. See Section~\ref{discussion} for detailed comparison.

\subsection{Design Choices}\label{sec:design_choices}

\begin{figure}[h]
    \centering
    \begin{minipage}[t]{0.48\textwidth}
        \centering
        \includegraphics[width=\textwidth]{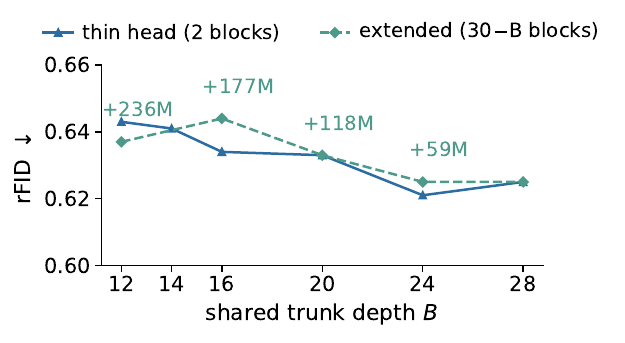}
        \subcaption{Branch point ablation.}
        \label{fig:branch}
    \end{minipage}
    \hfill
    \begin{minipage}[t]{0.48\textwidth}
        \centering
        \includegraphics[width=\textwidth]{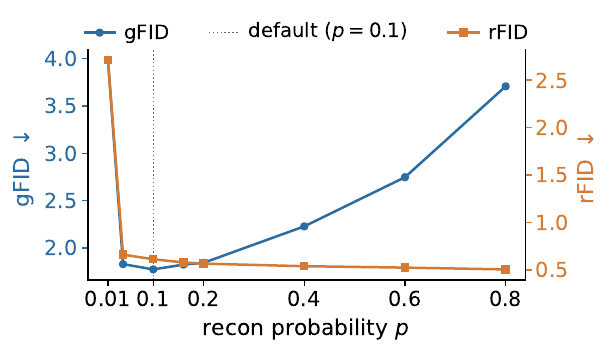}
        \subcaption{Routing probability ablation.}
        \label{fig:routing}
    \end{minipage}
    \caption{
    \textbf{Ablations on DJT design.}
    (a) Effect of the branch point. The thin-head variant fixes the reconstruction head to two blocks while varying the branch point at $B$-th layer. For the extended-head variant, the total decoding depth is fixed to 30 blocks: decreasing the shared backbone depth $B$ correspondingly increases the reconstruction head. Annotations indicate the additional parameters relative to $B{=}28$. 
    (b) Effect of the routing probability $p$ on generation and reconstruction quality. 
    }
    \label{fig:ablations}
\end{figure}

\paragraph{Where should the two tasks branch?}
We first examine how the branch point between shared backbone and task-specific heads affects reconstruction. 
To obtain a general guidance, we conduct this ablation on DJT-XL, whose denoising and decoding paths each contain 30 transformer blocks.
We vary the branch point $B$, while extending the reconstruction-specific head so that the complete decoding path always remains 30 blocks deep. 
Thus, decreasing $B$ redistributes blocks from the shared backbone to the reconstruction-specific head without changing the total decoding depth, but increases the number of unique parameters. All the variants are trained for 100 epochs.

Interestingly, increasing reconstruction-specific capacity does not improve reconstruction. 
As shown by the extended-head curve in
Figure~\ref{fig:branch}, moving the branch point from $B{=}28$ to $B{=}12$ adds 236M unique parameters, yet results in a higher (worse) rFID.
In other words, allocating blocks to the shared backbone is more effective than allocating the same blocks exclusively to reconstruction-specific head.

We further fix the reconstruction head to only two blocks and vary the depth of the shared backbone. Reconstruction generally improves as the shared backbone becomes deeper, with the gain largely saturating around $B{=}24$. Together, these results show that, \textit{under joint training, allocating capacity to the shared backbone benefits more than increasing reconstruction-specific capacity.}  We therefore adopt $B{=}28$ in DJT-XL,
leaving only a lightweight two-block reconstruction head while maximizing
parameter sharing. Note that the gFID remains approximately the same, as the denoising branch remains unchanged during this sweep.

\paragraph{Routing probability.}
We next study the effect of reconstruction probability $p$, which controls how training budgets are allocated between the denoising and reconstruction objectives.
Figure~\ref{fig:routing} reports the results after 100 epochs training, and shows the trade-off clearly. Increasing $p$ consistently improves reconstruction, but eventually degrades generation as fewer samples are assigned to denoising. 
In contrast, an extremely small reconstruction probability ($p{=}0.01$) is insufficient to train the decoding path effectively. 
We use $p{=}0.1$ by default, which preserves the best generation performance while already capturing most of the reconstruction gain.

\section{Discussion}\label{discussion}
Our unified design, which contains a shared backbone with lightweight task-specific heads and joint training, brings two complementary benefits to the generation pipeline. In this section, we first detail these two benefits, then show that the same design can be extended beyond RAE, and finally provide one possible explanation for our better performance. Unless otherwise stated, all experiments in this section use DJT-S trained for 100 epochs.

\begin{table}[h]
    \centering
    \caption{\textbf{Comparison of generation quality and efficiency.} All pipelines use the same DiT$^{\mathrm{DH}}$-S~\citep{RAE} denoising architecture and are evaluated on 50K samples without guidance.}
    \label{tab:small_pipeline}
    \begin{tabular}{lccc}
        \toprule
        Pipeline & gFID $\downarrow$ & Params & Dec.\ Gflops \\
        \midrule
        RAE + Dec-B & 7.41 & 283M & 22.2 \\
        RAE + Dec-XL & 5.77 & 612M & 106.7 \\
        DJT & \textbf{5.02} & \textbf{212M} & \textbf{9.4} \\
        \bottomrule
    \end{tabular}
\end{table}

\paragraph{A more efficient generation pipeline.}
By reusing the same backbone for denoising and decoding, DJT substantially reduces the number of unique parameters required by the complete generation pipeline and enables a lightweight, computationally efficient decoding path. While Table~\ref{tab:imagenet256_main} demonstrates this advantage at the XL scale, we further examine whether it persists at a smaller scale. We compare DJT-S with RAE pipelines using the same denoising architecture but different independently trained RAE decoders. As shown in Table~\ref{tab:small_pipeline}, DJT-S achieves a 50K unguided gFID of 5.02 with only 212M unique parameters and 9.4 decoding Gflops. In comparison, the RAE pipeline with Dec-B uses more parameters and more than twice the decoding computation, yet obtains a substantially worse gFID of 7.41. Scaling the decoder to Dec-XL improves the gFID to 5.77, but requires nearly $3\times$ the total parameters and over $10\times$ the decoding computation of DJT-S. These results show that the efficiency gains of the unified design do not come at the cost of generation quality, yielding a better balance between generation quality, parameter count, and decoding cost.

\begin{figure}[h]
    \centering
    \color{fix}
    \includegraphics[width=\linewidth]{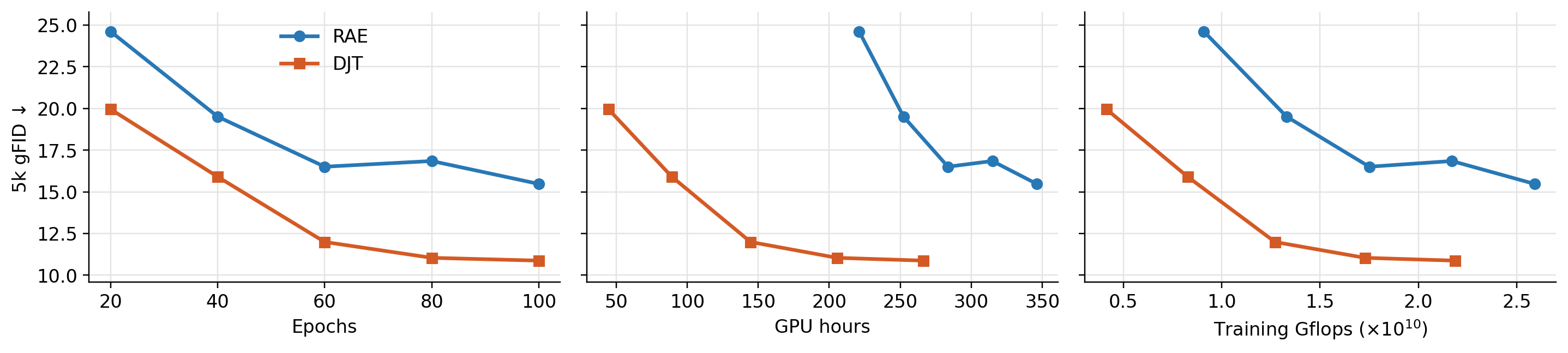}
    \caption{
        \textbf{Training convergence and efficiency of RAE and DJT-S.} From left to right: 5K gFID versus training epochs, cumulative GPU hours, and cumulative training Gflops. For RAE, epochs refer to denoiser training, while GPU hours and Gflops also include the separate decoder training. Both methods are evaluated using EMA models on 5,000 class-balanced samples without guidance.
    }
    \label{fig:training_convergence}
\end{figure}

{\color{fix}
\paragraph{A more efficient training pipeline.}
\label{sec:training_efficiency}
The unified design also reduces training cost by training the denoiser and decoder in parallel within a single training loop, rather than in two separate stages. Figure~\ref{fig:training_convergence} compares DJT-S with the RAE pipeline using Dec-B, whose cost covers both decoder training (16 epochs) and denoiser training (100 epochs). DJT-S achieves a lower gFID at every checkpoint, reaching 10.87 versus 15.47 after 100 epochs (5K gFID, which is higher than the 50K results in Table~\ref{tab:small_pipeline}), while requiring 23\% fewer GPU hours (266 versus 346) and 16\% fewer training Gflops ($2.19\times10^{10}$ versus $2.59\times10^{10}$) in total. See Appendix~\ref{app:training_cost} for a detailed cost breakdown.
}

\begin{figure}[h]
    \centering
    \begin{minipage}[t]{0.48\textwidth}
        \centering
        \includegraphics[width=\linewidth]{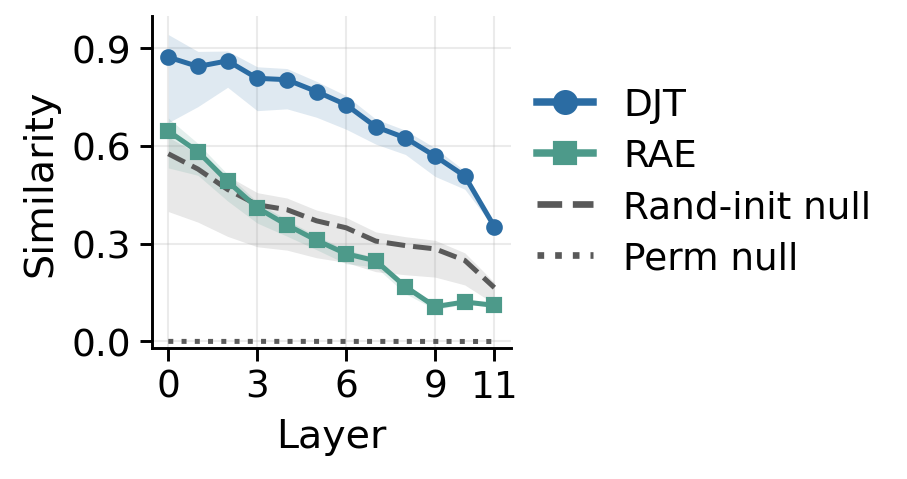}
        \caption{Layer-wise Unbiased CKA between denoising and reconstruction modes in DJT.}
        \label{fig:djt_unbiased_cka}
    \end{minipage}
    \hfill
    \begin{minipage}[t]{0.48\textwidth}
        \centering
        \includegraphics[width=\linewidth]{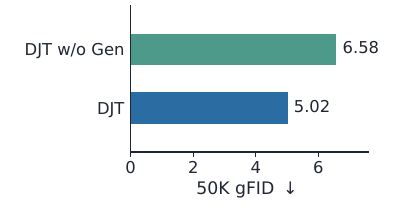}
        \caption{Effect of joint training on DJT's ability to decode generated latents.}
        \label{fig:ablation_joint_train}
    \end{minipage}
\end{figure}

\paragraph{Joint training strengthens representation alignment.}
\label{sec:joint_representation_similarity}

We compute the layer-wise representational similarity of DJT's shared backbone under denoising and reconstruction modes following the same protocol as in Section~\ref{sec:representation_analysis}. As shown in Figure~\ref{fig:djt_unbiased_cka}, DJT maintains substantially higher similarity than RAE across all layers, indicating that joint optimization reinforces cross-task alignment. It also surpasses the randomly initialized model with identical design, which validates its co-optimization beyond simple parameter sharing. 
To verify whether this similarity also reflects functional compatibility rather than simple statistical alignment, we take one step further and conduct activation patching between the two modes following~\citet{patching}. It shows that early-layer representations can be exchanged with little effect on the output, whereas deeper-layer exchanges lead to rapid degradation, consistent with the depth-dependent similarity trend. See Appendix~\ref{app:activation_patching} for details.

\paragraph{Joint training goes beyond parameter sharing.}

Beyond the parameter and computation efficiency enabled by sharing, DJT also brings denoising and reconstruction into the same optimization framework. Through the shared backbone, the denoising objective can directly shape the representations that are subsequently used for decoding. This captures a key motivation behind end-to-end optimization of the generation
pipeline~\citep{REPE-E,Unified-Latents}: the generative objective can influence components beyond the denoiser itself. To examine whether this influence translates into better generation performance, we remove the denoising task and train the same backbone and decoding head solely
for reconstruction, following the RAE decoder training recipe but extending training from 16 to 20 epochs, as shown in Figure~\ref{fig:ablation_joint_train}. Using DJT-S as the denoiser, this variant (DJT w/o Gen) obtains a 50K gFID of 6.58, compared with 5.02 for DJT. The improved gFID shows that unification provides more than parameter and computation efficiency, it also allows the denoising objective to shape the shared backbone that eventually improve the final generation quality.

\begin{table}[h]
    \centering
    \color{fix}
    \caption{\textbf{Generalization across latent spaces and image resolutions.}
    Generation quality is evaluated using 50K unguided gFID. Since the pipelines compared within each latent space use the same denoiser architecture, Gflops are reported only for the latent-to-image decoding path.}
    \label{tab:latent_resolution_extension}
    \small
    \begin{tabular}{ll lcc}
        \toprule
        Latent Space & Resolution & Pipeline & gFID $\downarrow$ & Gflops $\downarrow$ \\
        \midrule
        \multirow{2}{*}{SD-VAE}
        & \multirow{2}{*}{$256^2$}
        & DiT & 24.71 & 310.4 \\
        & & DJT & \textbf{20.87} & \textbf{22.1} \\
        \cmidrule(lr){1-5}
        \multirow{2}{*}{VA-VAE}
        & \multirow{2}{*}{$256^2$}
        & DiT & 16.00 & 126.1 \\
        & & DJT & \textbf{11.85} & \textbf{22.1} \\
        \cmidrule(lr){1-5}
        \multirow{2}{*}{DINOv3}
        & \multirow{2}{*}{$256^2$}
        & RAE & 8.82 & 22.2 \\
        & & DJT & \textbf{8.59} & \textbf{9.4} \\
        \cmidrule(lr){1-5}
        \multirow{2}{*}{DINOv2}
        & \multirow{2}{*}{$512^2$}
        & RAE & 7.53 & 88.3 \\
        & & DJT & \textbf{6.70} & \textbf{37.5} \\
        \bottomrule
    \end{tabular}
\end{table}

{\color{fix}
\paragraph{Generalization across Latent Spaces and Resolutions.}
To examine the generality of our unified framework, we extend DJT beyond the DINOv2 latent space and $256\times256$ resolution. Specifically, we directly apply the same joint denoising-and-decoding formulation to two VAE latent spaces (SD-VAE~\citep{LDM} and VA-VAE~\citep{VA-VAE}), the multi-layer DINOv3~\citep{DINOv3} latent space used in RAEv2~\citep{singhImprovedBaselinesRepresentation2026}, and the DINOv2 latent space at $512\times512$ resolution. As shown in Table~\ref{tab:latent_resolution_extension}, DJT improves gFID from 24.71 to 20.87 on SD-VAE and from 16.00 to 11.85 on VA-VAE, while dramatically reducing the decoding cost from 310.4 and 126.1 Gflops to 22.1 Gflops in both cases. When applied to the multi-layer DINOv3 latent space, DJT further improves gFID from 8.82 to 8.59. At $512\times512$ resolution, DJT reduces gFID from 7.53 to 6.70. These results demonstrate that the proposed unified design generalizes across diverse latent representations and image resolutions, consistently improving generation quality while substantially reducing decoding computation.
}

\begin{figure}[h]
    \centering
    \includegraphics[width=\linewidth]{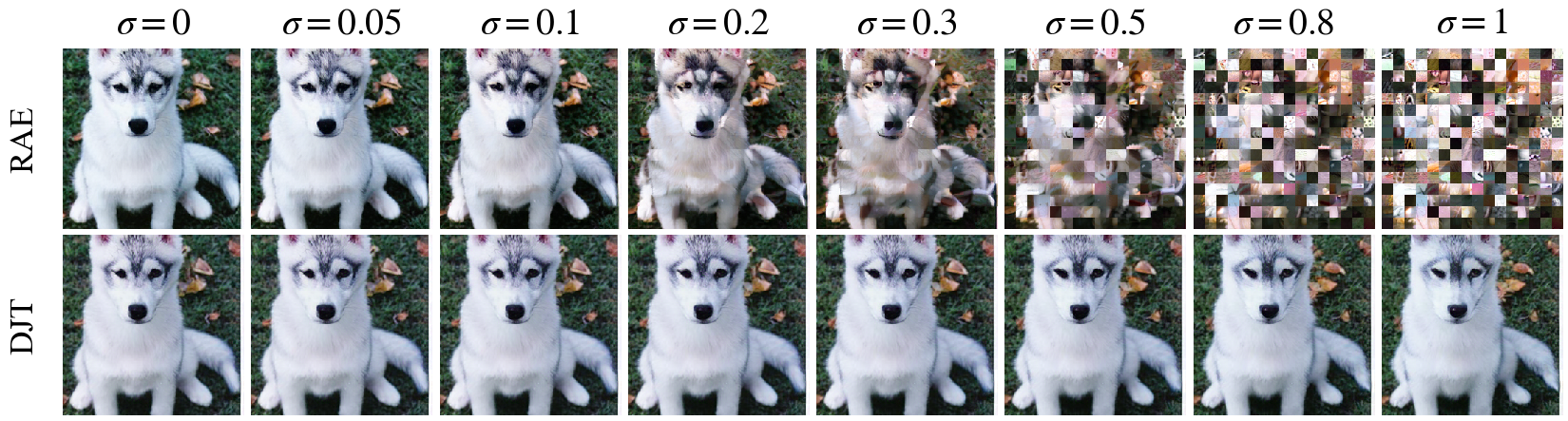}
    \caption{\textbf{Qualitative comparison of decoder robustness.} In each column, we show RAE and DJT's decoded results from latents perturbed with strength $\sigma$.}
    \label{fig:vis_robust}
\end{figure}

\color{fix}
\begin{wraptable}{r}{0.48\textwidth}
    \vspace{-\intextsep}
    \centering
    \color{fix}
    \caption{Cross-decoding experiments with XL-scale models trained for 800 epochs. Latents generated by RAE-XL or DJT-XL are decoded using different decoders.}
    \label{tab:cross_decoding}
    \begin{tabular}{lcc}
        \toprule
        Denoiser  & RAE Dec-XL $\downarrow$ & DJT-XL $\downarrow$ \\
        \midrule
        RAE-XL & 1.42 & 1.29 \\
        DJT-XL & 1.44 & 1.29 \\
        \bottomrule
    \end{tabular}
\end{wraptable}

\paragraph{Robustness to distribution shift.}
As the train-test mismatch can affect generation quality~\citep{deltaVAE,givt}, a decoder that is more robust to this distribution shift may improve the final generation performance.  To evaluate the robustness of our resulting decoder, we first conduct cross-decoding experiments, where latents generated by either RAE or DJT are fixed and decoded using different decoders. As shown in Table~\ref{tab:cross_decoding}, DJT achieves lower gFID regardless of the denoiser used. Notably, this advantage persists even with strong generators (XL-scale models trained for 800 epochs). We further perturb the latents with Gaussian noise $\epsilon$ at strength $\sigma$, as $z' = z + \sigma\epsilon$ to simulate the distribution shifts, and visualize the decoded results. As shown in Figure~\ref{fig:vis_robust}, the DJT decoder achieves better visual quality under stronger perturbations. These results suggest that joint training enables the decoder to better handle deviations from the encoded-latent distribution. We hypothesize that this robustness arises because the shared backbone is also optimized by the denoising objective, which requires processing latents across a broad range of signal-noise ratios. For decoding, this improves its ability to extract useful information from imperfect latents, thereby enhancing robustness. 
\par
\normalcolor

\section{Conclusion}
We proposed DJT, a Denoise-decode Joint Transformer which simultaneously learns latent denoising and image reconstruction through a shared backbone and two task-specific heads. The analysis shows that joint training reshaped the shared representations and improved robustness of the decoder to distribution shift between encoded and generated latents. 
Experiments within the VA-VAE latent space validated that joint training extends beyond high-dimensional representation spaces. On ImageNet $256 \times 256$, DJT-XL achieved a gFID of 0.97 using fewer parameters than the RAE baseline. These findings demonstrated that joint denoising and decoding offers an effective approach to improving image generation by making the decoder more robust to latent distribution shift.

\subsection*{AI use statement}


In this work, we use generative AI tools to improve readability, and provide feedback on research methodology.

We \textbf{do not} use generative AI tools to generate synthetic datasets, help develop theoretical models or conceptual frameworks, formulate mathematical claims, provide critical ingredients for proving mathematical claims, assist in writing proofs, propose or refine hypotheses, assist with translation, implement methods, or interpret results. Cleaning and reformatting datasets and supporting qualitative and thematic data analysis are not applicable to this work.

We have reviewed all AI-assisted work and manually verified the technical accuracy, claims, and references in the manuscript, as well as the correctness of any AI-assisted code. As human authors, we assume full responsibility for the final content of this work.





\subsection*{Reproducibility statement}
Section~\ref{gen_inst} specifies the DJT architecture, task routing, training objectives, and sampling procedure. Section~\ref{Experiments} describes the experimental setup, baselines, and evaluation metrics. Appendix~\ref{app:details} provides details on ImageNet preprocessing, training details, model configurations, and evaluation settings. The protocols for the representation comparisons and activation-patching experiments are given in Appendices~\ref{app:similarity_metrics} and~\ref{app:activation_patching}, respectively. We have also made the code implementation and checkpoints publicly available.




\bibliography{iclr2027_conference}
\bibliographystyle{iclr2027_conference}

\appendix

{\color{fix}
\section{Distribution-Gap Metrics}
\label{app:distribution_gap_metrics}

\paragraph{Computation of Latent-FD.}
Latent-FD measures the Fréchet distance between two sets of latents. In our experiments, these sets consist of 50,000 latents generated by the latent denoiser and latents obtained by encoding all 1,281,167 ImageNet training images, respectively. We use DDT$^{\mathrm{DH}}$-XL~\citep{RAE} as the latent denoiser in the DINOv2 latent space and LightningDiT-XL~\citep{VA-VAE} in the VA-VAE latent space, both trained for 800 epochs. In the SD-VAE~\citep{LDM} latent space, we use the officially released SiT-XL/2~\citep{SiT} checkpoint.

Both generated and real-image latents have shape $(H,W,D)$, where $(H,W,D)=(32,32,4)$ for SD-VAE, $(16,16,32)$ for VA-VAE, and $(16,16,768)$ for DINOv2. For a real image $x$, the raw latent is obtained as
\begin{equation}
    \boldsymbol{z}^{\mathrm{raw}} =
    \begin{cases}
        \text{a sample from }q_{\phi}(\boldsymbol{z}\mid x),
            & \text{SD-VAE and VA-VAE},\\
        E_{\mathrm{DINOv2}}(x),
            & \text{DINOv2}.
    \end{cases}
\end{equation}
It is normalized using the released statistics of the corresponding model:
\begin{equation}
    \widetilde{z}_{i,j,c} =
    \begin{cases}
        \displaystyle
        \gamma\, z^{\mathrm{raw}}_{i,j,c},
            & \text{SD-VAE},\\[8pt]
        \displaystyle
        \frac{z^{\mathrm{raw}}_{i,j,c}-m_c}{s_c},
            & \text{VA-VAE},\\[8pt]
        \displaystyle
        \frac{z^{\mathrm{raw}}_{i,j,c}}
             {\sqrt{v_{i,j,c}+\epsilon}},
            & \text{DINOv2},
    \end{cases}
    \qquad \epsilon=10^{-5},
\end{equation}
where $\gamma=0.18215$ is the scaling factor of SD-VAE, $m_c$ and $s_c$ are channel-wise means and standard deviations, and $v_{i,j,c}$ denotes the variance at each spatial position and channel. Generated latents are already in the normalized space. For both real-image and generated latents, spatial averaging gives
\begin{equation}
    \bar{\boldsymbol{z}}
    = \frac{1}{HW}
      \sum_{i=1}^{H}\sum_{j=1}^{W}
      \widetilde{\boldsymbol{z}}_{i,j,:}
    \in\mathbb{R}^{D}.
\end{equation}
For each set of pooled features, we estimate the full $D\times D$ sample covariance matrix using float64 accumulation and an $N-1$ denominator, without covariance shrinkage. Latent-FD is then computed without additional whitening or dimensionality reduction.

\paragraph{C2ST.}
C2ST~\citep{C2ST} employs a ResNet-18~\citep{ResNet} with minimal modifications to its input stem and classification head to directly process latent tensors of shape $(H,W,D)$, while retaining the standard residual backbone. The classifier distinguishes between real encoded latents and generated latents. Each source contains 50,000 samples, with real latents obtained from ImageNet validation images. A fixed class-stratified split assigns 30,000/10,000/10,000 samples from each source to the training, validation, and test sets, respectively. The learning rate and checkpoint are selected using validation data only. Across three training seeds, the test accuracy is $60.30 \pm 0.43\%$ for VA-VAE and $85.22 \pm 0.32\%$ for DINOv2 (mean $\pm$ SD).

We further evaluate C2ST across different training set sizes (5k–30k samples per source) using ResNet-18 and model architectures (half-width ResNet-18, ResNet-18, and ResNet-34) using 30k training samples per source. Across these settings, generated and real latents remain more distinguishable in DINOv2 space than in VA-VAE space.
}

\section{Experiment Details}
\label{app:details}

\paragraph{Data and latent space.}
All experiments use ImageNet-1K~\citep{Imagenet} at $256\times256$ resolution with the ADM
preprocessing pipeline~\citep{dhariwal2021diffusion}: every training image is center-cropped to
$256\times256$ and randomly flipped horizontally. Following RAE~\citep{RAE}, the latent space is
produced by a frozen DINOv2-B encoder with registers~\citep{DINOv2, DINOv2Reg}, which yields
$16\times16=256$ patch tokens of $768$ channels. 

\paragraph{Model architecture.}
The shared backbone follows DiT$^{\mathrm{DH}}$~\citep{RAE,DDT}, with an additional mode embedding in the AdaLN conditioning:
\begin{equation}
    \boldsymbol{c}=\mathrm{SiLU}\big(\mathrm{Emb}(t)+\mathrm{Emb}(y)\big)+\mathrm{Emb}({m}),
    \label{eq:conditioning}
\end{equation}
where $m$ denotes the mode token introduced in Section~\ref{gen_inst}. The mode embedding is initialized to zero. In reconstruction mode, the null label is used and $t$ is fixed to $0$. The time embedding is re-injected into the backbone output only in denoising mode, so the decoding head receives a time-independent representation.

The denoising head follows the shallow-but-wide head of DiT$^{\mathrm{DH}}$. The decoding head is a lightweight ViT with pixel-unshuffle operation. Its width and feed-forward dimension follow the RAE decoder convention at the corresponding
scale ($768/3072$ for DJT-S and $1152/4096$ for DJT-XL), while its depth stays at two blocks.

\paragraph{Training configuration. }
We follow RAE for timestep sampling and latent noise augmentation. Before latent normalization, each reconstruction latent is perturbed as $\boldsymbol{z}+\sigma\boldsymbol{\epsilon}$,
where $\sigma\sim\mathcal{U}(0,\tau)$ is drawn independently per sample and
$\boldsymbol{\epsilon}\sim\mathcal{N}(0,I)$.

The reconstruction loss is
\begin{equation}
    \ell_{\text{dec}}=\ell_1+\ell_{\text{perc}}
    +\lambda_{\text{adv}}\,a\,\ell_{\text{adv}},
    \label{eq:recon_loss}
\end{equation}
where $\ell_1$ is the pixelwise $\ell_1$ reconstruction loss and $\ell_{\text{perc}}$ is the
weighted average of VGG16 LPIPS~\citep{lpips} and a perceptual loss computed with a frozen
ConvNeXt-S, with weights $1.0$ and $0.1$, respectively, following
MaskBit~\citep{weberMaskBitEmbeddingfreeImage2024}. The adversarial loss $\ell_{\text{adv}}$
uses a ViT-S/8 discriminator. Following RAE, we set the base weight
$\lambda_{\text{adv}}=0.75$ and use an adaptive weight $a$ capped at $10^4$.
More training hyperparameters are listed in Table~\ref{tab:experiment_details}.

\paragraph{Evaluation protocol. }
For generation, we use EMA weights and generate $50{,}000$ images with $50$ images per class. Reconstruction quality (rFID) is evaluated on $50{,}000$ ImageNet validation images using the same InceptionV3 feature extractor.

For guided generation, we follow RAE's implementation of autoguidance~\citep{autoguidance} over the full interval $t\in[0,1]$. The auxiliary models for DJT-S and DJT-XL are DJT-S checkpoints from epochs $20$ and $14$, respectively. Guidance scales are listed in Table~\ref{tab:experiment_details}.

\begin{table}[h]
\caption{Experiment details for DJT on ImageNet-1K at $256\times256$. The two variants share the
same latent space, objective, optimizer, and sampler.}
\label{tab:experiment_details}
\centering
\small
\setlength{\tabcolsep}{5pt}
\begin{tabular}{lcc}
\toprule
Setting & DJT-S & DJT-XL \\
\midrule
\multicolumn{3}{l}{\textit{Latent space}} \\
Encoder (frozen) & DINOv2-B & DINOv2-B \\
Encoder input resolution & $224\times224$ & $224\times224$ \\
Latent size & $16\times16\times768$ & $16\times16\times768$ \\
Sequence length & 256 & 256 \\
\midrule
\multicolumn{3}{l}{\textit{Architecture}} \\
Shared backbone depth $B$ & 12 & 28 \\
Shared backbone width & 384 & 1152 \\
Backbone attention heads & 6 & 16 \\
Denoising head depth / width & 2 / 2048 & 2 / 2048 \\
Denoising head attention heads & 16 & 16 \\
Decoding head depth / width & 2 / 768 & 2 / 1152 \\
Decoding head patch size & 16 & 16 \\
Params (shared backbone) & 33.1M & 673.7M \\
Params (denoising head) & 163.4M & 165.0M \\
Params (decoding head) & 15.3M & 32.0M \\
Params (total) & 211.7M & 870.7M \\
\midrule
\multicolumn{3}{l}{\textit{Training}} \\
Epochs & 100 & 800 \\
Global batch size & 1024 & 1024 \\
Steps per epoch & 1{,}251 & 1{,}251 \\
Precision & \texttt{fp32} & \texttt{fp32} \\
Optimizer & AdamW & AdamW \\
$(\beta_1,\beta_2)$ & (0.9, 0.95) & (0.9, 0.95) \\
Weight decay & 0 & 0 \\
Peak learning rate & $2\times10^{-4}$ & $2\times10^{-4}$ \\
LR schedule target at epoch 800 & $2\times10^{-5}$ & $2\times10^{-5}$ \\
LR schedule & \multicolumn{2}{c}{constant for 40 epochs, then linear decay until epoch 800} \\
Gradient clipping & 1.0 & 1.0 \\
EMA decay & 0.9995 & 0.9995 \\
Reconstruction routing probability $p$ & 0.1 & 0.1 \\
Class-dropout probability & 0.1 & 0.1 \\
Latent noise augmentation $\tau$ & 0.8 & 0.8 \\
Timestep distribution & \multicolumn{2}{c}{logit-normal$(0,1)$, shift $s\approx6.93$} \\
Perceptual weights (LPIPS / ConvNeXt-S) & 1.0 / 0.1 & 1.0 / 0.1 \\
Adversarial base weight $\lambda_{\text{adv}}$ & 0.75 & 0.75 \\
Adaptive adversarial weight cap & $10^4$ & $10^4$ \\
Discriminator & \multicolumn{2}{c}{frozen DINO ViT-S/8, spectral-norm heads, hinge loss} \\
\midrule
\multicolumn{3}{l}{\textit{Sampling and evaluation}} \\
Sampler & Euler ODE & Euler ODE \\
NFE & 50 & 50 \\
Samples for gFID & 50{,}000 & 50{,}000 \\
Guidance (guided evaluation) & autoguidance, $w=1.81$ & autoguidance, $w=1.44$ \\
\bottomrule
\end{tabular}
\end{table}

{\color{fix}
\section{Training Cost Analysis}
\label{app:training_cost}

We compare the training costs of RAE and DJT-S. RAE consists of a latent denoiser with 196.5M parameters and a decoder with 86.4M parameters, whereas DJT-S has 211.7M parameters in total. All training times are measured on 8 NVIDIA A800 80GB GPUs using FP32 precision, following the default RAE training configuration.

\paragraph{Per-step Training Time.}
Table~\ref{tab:training_time} reports the training time per step as training components are progressively enabled.
For the RAE decoder, introducing discriminator updates and the generator adversarial loss substantially increases the training time from 0.985 to 3.045 seconds per step.
In contrast, DJT-S requires 1.096 seconds per step with all training components enabled due to its routing training policy. This comparison highlights the lower per-step decoder training cost of DJT-S, particularly when adversarial training is involved.

\begin{table}[t]
    \centering
    \color{fix}
    \caption{
        Training time per step with progressively enabled training components.
        Each row includes all components in the preceding rows of the same model.
        DJT-S uses stochastic routing between denoising and reconstruction.
    }
    \label{tab:training_time}
    \begin{tabular}{llc}
        \toprule
        Model & Enabled training components
              & Time (s/step) $\downarrow$ \\
        \midrule
        \multirow{3}{*}{RAE Decoder}
        & Reconstruction + perceptual losses & 0.985 \\
        & \quad + Discriminator updates & 1.929 \\
        & \quad + Generator adversarial loss & 3.045 \\
        \midrule
        RAE Denoiser
        & Denoising loss & 0.563 \\
        \midrule
        \multirow{3}{*}{DJT-S}
        & Denoising / reconstruction + perceptual losses & 0.803 \\
        & \quad + Discriminator updates & 0.901 \\
        & \quad + Generator adversarial loss & 1.096 \\
        \bottomrule
    \end{tabular}
\end{table}

\paragraph{Total Training Cost.}
Table~\ref{tab:training_cost} compares the total training costs and generation quality on ImageNet $256\times256$. For RAE, the decoder is trained for 16 epochs, while the latent denoiser is trained for 100 epochs. DJT-S is trained for 100 epochs with a reconstruction-example budget equivalent to 10 epochs on ImageNet-1K.

\begin{table}[t]
    \centering
    \color{fix}
    \caption{
        Comparison of total training costs and generation quality
        on ImageNet $256\times256$.
        DJT-S jointly trains the denoiser and decoder, with a
        reconstruction-example budget equivalent to 10 epochs
        on ImageNet-1K.
    }
    \label{tab:training_cost}
    \begin{tabular}{lcccc}
        \toprule
        Model
        & \shortstack{Decoder Training\\(GPU-hours) $\downarrow$}
        & \shortstack{Denoiser Training\\(GPU-hours) $\downarrow$}
        & \shortstack{Total Training\\(GPU-hours) $\downarrow$}
        & 50K gFID $\downarrow$ \\
        \midrule
        RAE
        & 190 (16 epochs)
        & 156
        & 346
        & 7.41 \\
        DJT-S (Ours)
        & \multicolumn{2}{c}{Joint training}
        & \textbf{266}
        & \textbf{5.02} \\
        \bottomrule
    \end{tabular}
\end{table}
}

\section{Representation Analysis Protocol and Supplementary Results}
\label{app:similarity_metrics}

\subsection{Evaluation Protocol}
\label{app:representation_protocol}

\begin{figure}[h]
    \centering
    \includegraphics[width=0.75\linewidth]{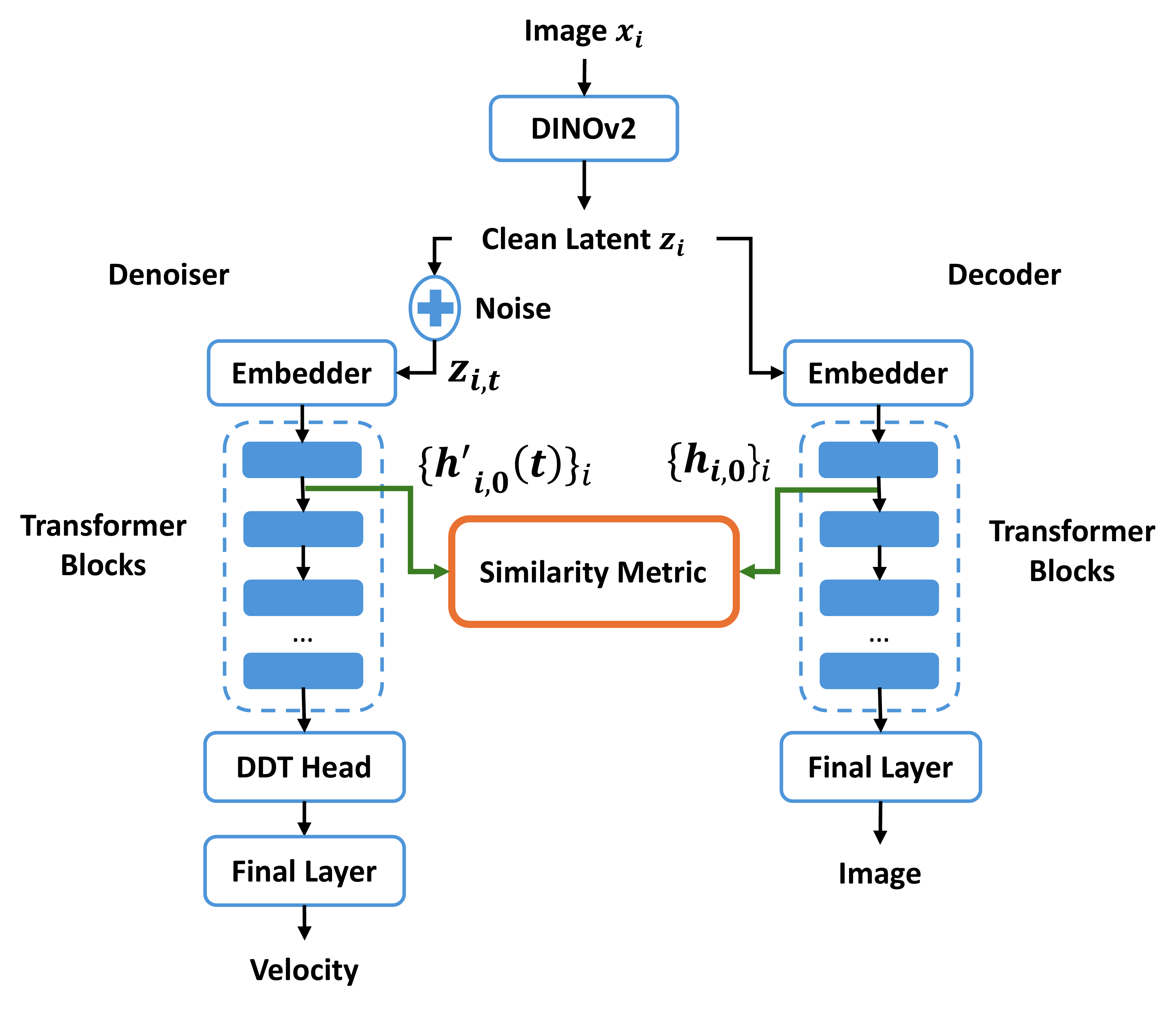}
    \caption{Illustration of the layer-wise similarity computation for RAE, using the first layer as an example. The denoiser receives the noisy latent and the decoder receives the clean latent of the same image. Green lines mark the outputs of the two layers being compared. The same computation is applied to all 12 pairs of corresponding layers. For DJT, the denoiser and decoder are replaced by the shared backbone in denoising and reconstruction modes, respectively.}
    \label{fig:Similarity_sketch}
\end{figure}

\paragraph{Models.} For RAE, we use DiT$^{\mathrm{DH}}$-S, trained for 100 epochs with the official codebase, as the denoiser and the released ViT-B as the decoder. As shown in Figure~\ref{fig:Similarity_sketch}, we compare the outputs of their 12 corresponding layers (0--11), excluding the denoiser’s shallow wide head to match the decoder’s 12-layer architecture. For our unified model, we use DJT-S trained for 100 epochs and compare the outputs at each of the 12 shared backbone layers under denoising and reconstruction modes, excluding both task-specific heads.

\paragraph{Implementation.} In both RAE and DJT, the denoiser and the decoder are compared over the same number of layers with $N=12$. for DJT, they correspond to the shared backbone in denoising and reconstruction modes, respectively. Given an image $x_i$, the frozen DINOv2 encoder produces its clean latent $\mathbf{z}_i$. The decoder takes $\mathbf{z}_i$ directly as input, and we record the outputs of its $N$ Transformer blocks as $\{\mathbf{h}_{i,0},\dots,\mathbf{h}_{i,N-1}\}$. The input to the denoiser instead depends on the timestep $t$: at timestep $t$, it receives the noisy latent
\begin{equation}
    \mathbf{z}_{i,t}=(1-t)\mathbf{z}_i+t\boldsymbol{\epsilon}_i,
    \qquad \boldsymbol{\epsilon}_i\sim\mathcal{N}(0,I),
    \label{eq:representation_analysis_input}
\end{equation}
and we record the outputs of its $N$ Transformer blocks as $\{\mathbf{h}'_{i,0}(t),\dots,\mathbf{h}'_{i,N-1}(t)\}$. For DJT, both inputs are fed to the same backbone together with the corresponding mode token. Each block output is mean-pooled over tokens, giving one representation vector per image and layer.

We repeat this procedure on 10,000 ImageNet validation images. Given a similarity metric $M$, the similarity at layer $j$ and timestep $t$ is computed between the representations of all images from the two models:
\begin{equation}
    S_j(t)=M\big(\{\mathbf{h}_{i,j}\}_{i=1}^{10{,}000},\ \{\mathbf{h}'_{i,j}(t)\}_{i=1}^{10{,}000}\big).
\end{equation}
Each timestep therefore yields one layer-wise similarity curve. We use $t\in\mathcal{T}=\{0.1,0.3,0.5,0.7,0.9\}$, which gives five curves. The reported curve is their mean, and the shaded region spans their minimum and maximum.

\paragraph{Baselines.} we introduce two null baselines: (1) a \emph{random-initialization baseline} that replaces the trained denoiser with a randomly initialized network of the same architecture, measuring the similarity attributable solely to architectural inductive biases and similar inputs. (2) a \emph{permutation baseline} that pairs representations derived from different underlying images and under different tasks, establishing the chance-level lower bound.

\subsection{Supplementary Results}

The main text measures layer-wise similarity with Unbiased CKA. To check that the conclusions do not depend on this choice of metric, we repeat both analyses with three additional metrics: Mutual $k$NN, CKNNA, and biased CKA, where Mutual $k$NN and CKNNA use $k=10$ nearest neighbors.

\begin{figure}[h]
    \centering
    \includegraphics[width=0.8\linewidth]{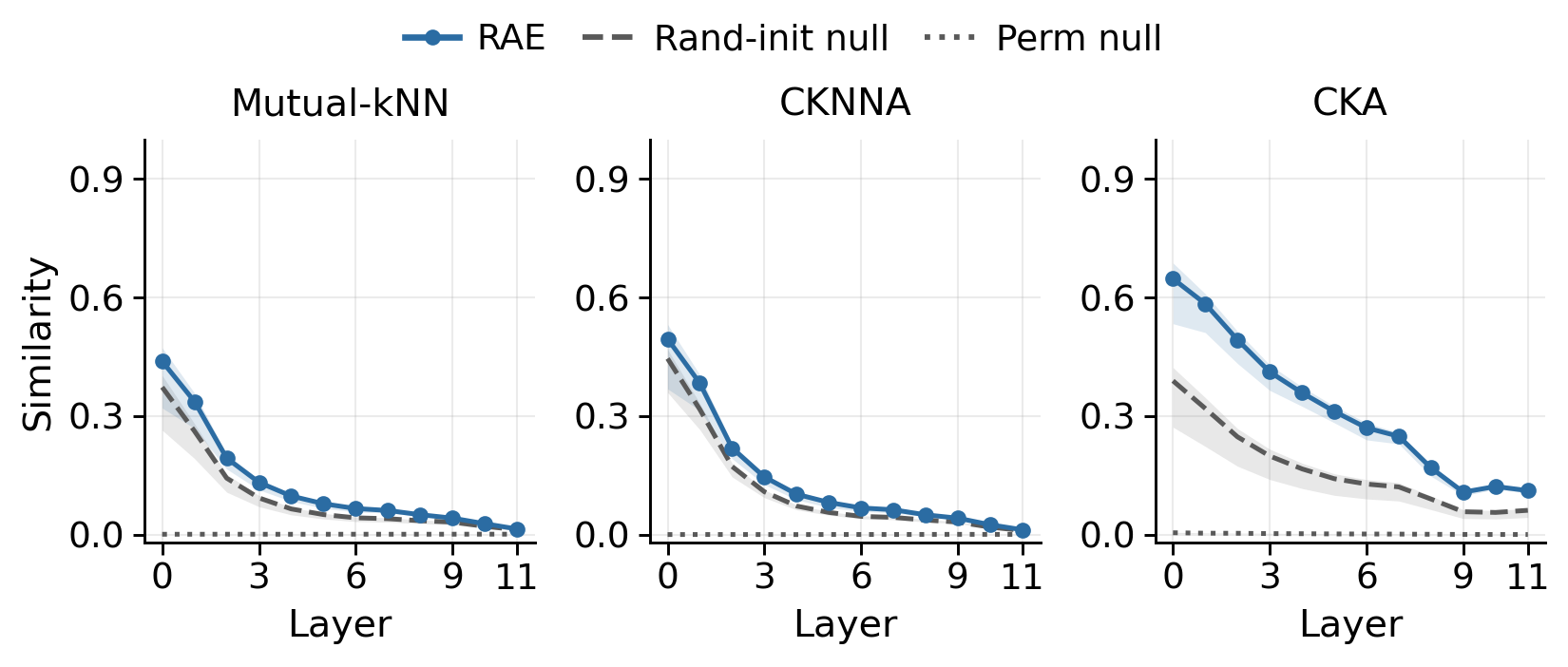}
    \caption{Layer-wise representational similarity between the independently trained RAE denoiser backbone and decoder, measured by Mutual $k$NN, CKNNA, and biased CKA.}
    \label{fig:all_similarity_metrics}
\end{figure}

\paragraph{Independently trained models.} As shown in Figure~\ref{fig:all_similarity_metrics}, all three metrics reproduce the pattern that Unbiased CKA shows in Section~\ref{sec:representation_analysis}: the similarity between the RAE denoiser and decoder is high in the early layers, decreases with depth, and stays above both null baselines at every layer.

\begin{figure}[ht]
    \centering
    \includegraphics[width=0.8\linewidth]{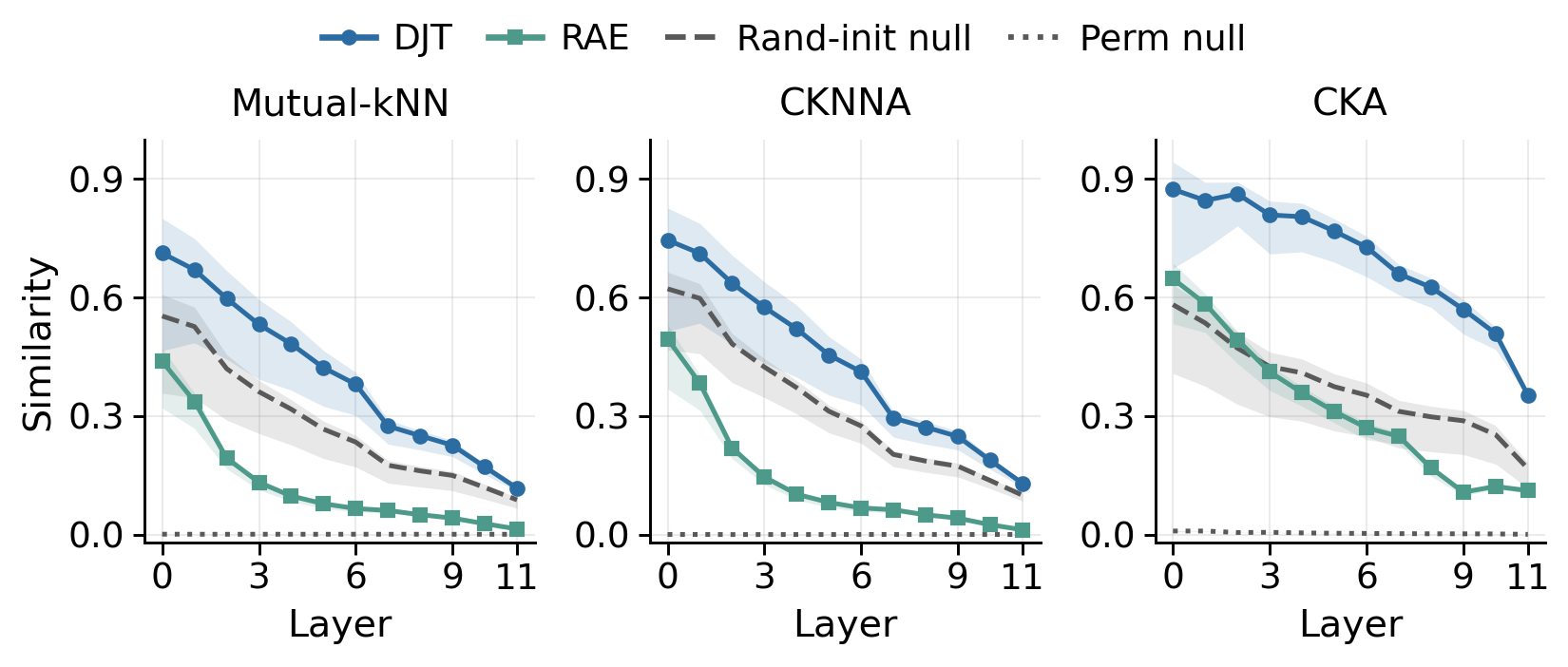}
    \caption{Layer-wise representational similarity between the denoising and reconstruction modes of DJT, measured by Mutual $k$NN, CKNNA, and biased CKA. The RAE curve from Figure~\ref{fig:all_similarity_metrics} is included for reference. Both null baselines are computed for DJT.}
    \label{fig:all_similarity_metrics_djt}
\end{figure}

\paragraph{Jointly trained backbone.} The DJT result in Section~\ref{sec:joint_representation_similarity} likewise holds under all three metrics (Figure~\ref{fig:all_similarity_metrics_djt}): the DJT curve lies above the RAE curve and both null baselines at every layer, and still decreases with depth.

\section{Functional Compatibility via Activation Patching}
\label{app:activation_patching}

Section~\ref{sec:joint_representation_similarity} shows that the shared backbone of DJT produces similar representations in its two modes. A high similarity score, however, does not guarantee functional compatibility: replacing the activations of one mode with those of the other may still change the output. We test this directly by patching activations between the two modes, one layer at a time.

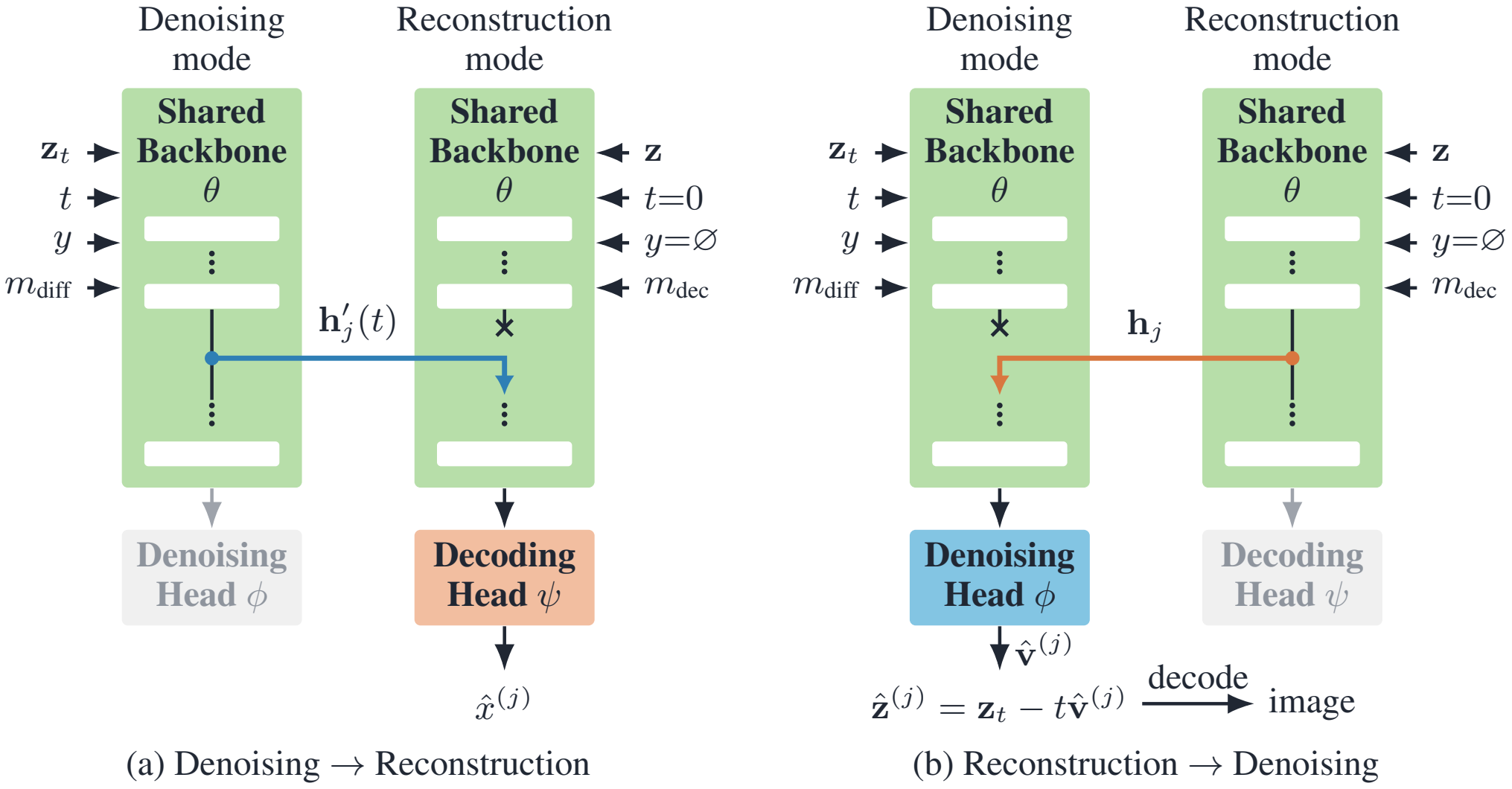
\begin{figure}[h]
    \centering
    \begin{tikzpicture}[x=1cm,y=1cm]

\definecolor{patchdiff}{HTML}{2F7FB5}
\definecolor{patchdec}{HTML}{D9773F}
\tikzset{
  layer/.style={draw=none, fill=white, rounded corners=1pt,
                minimum width=1.2cm, minimum height=0.22cm, inner sep=0pt},
  wire/.style={line width=0.85pt, draw=ink},
  patch/.style={-{Latex[length=5pt,width=5pt]}, line width=1.3pt},
  head/.style={minimum width=1.6cm, minimum height=0.85cm, inner sep=3pt},
  idle/.style={fill=black!6, text=rulegray!70},
  idleconn/.style={conn, draw=rulegray!60},
}

\def\ymode{6.3}      
\def\yback{3.675}    
\def\yj{3.6}         
\def\ycut{3.32}      
\def\ypatch{3.05}    
\def\yend{2.72}      
\def\ydots{2.55}     
\def\yhead{1.1}      
\def\ypanel{-0.65}   
\def\xAL{1.75}\def\xAR{4.35}      
\def\xBL{8.75}\def\xBR{11.35}     

\def\stackdots#1#2{\foreach \d in {-0.08,0,0.08} {\fill[ink] (#1,#2+\d) circle (0.025);}}

\def\backbonepass#1#2{%
  \node[backbone, minimum width=1.6cm, minimum height=3.55cm, inner sep=0pt] (#1) at (#2,\yback) {};
  \node[font=\small\bfseries, text=ink, align=center, inner sep=0pt] at (#2,4.9) {Shared\\Backbone\\$\theta$};
  \node[layer] at (#2,4.2) {};
  \stackdots{#2}{3.9}
  \node[layer] (#1-j) at (#2,\yj) {};
  \stackdots{#2}{\ydots}
  \node[layer] at (#2,2.2) {};
}

\def\cut#1{\draw[ink, line width=0.9pt] (#1-0.07,\ycut-0.07) -- (#1+0.07,\ycut+0.07)
                                      (#1-0.07,\ycut+0.07) -- (#1+0.07,\ycut-0.07);}

\def\denoisinginputs#1{%
  \foreach \lbl [count=\k] in {$\mathbf{z}_t$, $t$, $y$, $m_{\text{diff}}$} {
    \draw[conn] ($(#1.west)+(-0.3,1.6-0.4*\k)$) node[mathlbl, anchor=east] {\lbl} -- ++(0.3,0);
  }
}
\def\reconinputs#1{%
  \foreach \lbl [count=\k] in {$\mathbf{z}$, $t{=}0$, $y{=}\varnothing$, $m_{\text{dec}}$} {
    \draw[conn] ($(#1.east)+(0.3,1.6-0.4*\k)$) node[mathlbl, anchor=west] {\lbl} -- ++(-0.3,0);
  }
}

\backbonepass{AL}{\xAL}
\backbonepass{AR}{\xAR}
\denoisinginputs{AL}
\reconinputs{AR}
\node[panel title, anchor=north] at (\xAL,\ymode) {Denoising\\mode};
\node[panel title, anchor=north] at (\xAR,\ymode) {Reconstruction\\mode};

\node[denoise, head, idle] (ALhead) at (\xAL,\yhead) {Denoising\\Head $\phi$};
\draw[idleconn] (AL.south) -- (ALhead.north);

\node[decode, head] (ARhead) at (\xAR,\yhead) {Decoding\\Head $\psi$};
\draw[conn] (AR.south) -- (ARhead.north);
\draw[conn] (ARhead.south) -- ++(0,-0.4) node[mathlbl, anchor=north] {$\hat{x}^{(j)}$};

\draw[wire] (AL-j.south) -- (\xAL,\ydots+0.13);
\draw[wire] (AR-j.south) -- (\xAR,\ycut);
\cut{\xAR}
\draw[patch, draw=patchdiff] (\xAL,\ypatch) -- node[mathlbl, above] {$\mathbf{h}'_j(t)$} (\xAR,\ypatch) -- (\xAR,\yend);
\fill[patchdiff] (\xAL,\ypatch) circle (1.8pt);

\node[panel title, anchor=base] at ({(\xAL+\xAR)/2},\ypanel) {(a) Denoising $\to$ Reconstruction};

\backbonepass{BL}{\xBL}
\backbonepass{BR}{\xBR}
\denoisinginputs{BL}
\reconinputs{BR}
\node[panel title, anchor=north] at (\xBL,\ymode) {Denoising\\mode};
\node[panel title, anchor=north] at (\xBR,\ymode) {Reconstruction\\mode};

\node[denoise, head] (BLhead) at (\xBL,\yhead) {Denoising\\Head $\phi$};
\draw[conn] (BL.south) -- (BLhead.north);

\node[decode, head, idle] (BRhead) at (\xBR,\yhead) {Decoding\\Head $\psi$};
\draw[idleconn] (BR.south) -- (BRhead.north);

\draw[wire] (BR-j.south) -- (\xBR,\ydots+0.13);
\draw[wire] (BL-j.south) -- (\xBL,\ycut);
\cut{\xBL}
\draw[patch, draw=patchdec] (\xBR,\ypatch) -- node[mathlbl, above] {$\mathbf{h}_j$} (\xBL,\ypatch) -- (\xBL,\yend);
\fill[patchdec] (\xBR,\ypatch) circle (1.8pt);

\node[mathlbl, anchor=north] (Bz) at ($(BLhead.south)+(0,-0.4)$) {$\hat{\mathbf{z}}^{(j)}=\mathbf{z}_t-t\hat{\mathbf{v}}^{(j)}$};
\draw[conn] (BLhead.south) -- node[mathlbl, right] {$\hat{\mathbf{v}}^{(j)}$} (Bz.north);
\node[mathlbl, anchor=west] (Bimg) at ($(Bz.east)+(1.0,0)$) {image};
\draw[conn] (Bz.east) -- node[aux, above] {decode} (Bimg.west);

\node[panel title, anchor=base] at ({(\xBL+\xBR)/2},\ypanel) {(b) Reconstruction $\to$ Denoising};

\end{tikzpicture}
    \caption{Activation patching between the two modes of DJT, illustrated for layer $j$. In each panel, the two columns are forward passes of the same model in denoising mode and reconstruction mode. The cross marks the replaced output of layer $j$, and the heads shown in gray are not used.}
    \label{fig:activation_patching_schematic}
\end{figure}

\paragraph{Implementation.} We use the same DJT-S model as in Appendix~\ref{app:representation_protocol}. Given an image $x$, the frozen DINOv2 encoder produces its clean latent $\mathbf{z}$. In reconstruction mode, the backbone receives $\mathbf{z}$ directly. In denoising mode, it receives the noisy latent $\mathbf{z}_t=(1-t)\mathbf{z}+t\boldsymbol{\epsilon}$ with $\boldsymbol{\epsilon}\sim\mathcal{N}(0,I)$. We record the outputs of the 12 Transformer blocks of the shared backbone as $\{\mathbf{h}_0,\dots,\mathbf{h}_{11}\}$ in reconstruction mode and $\{\mathbf{h}'_0(t),\dots,\mathbf{h}'_{11}(t)\}$ in denoising mode. Without patching, the reconstruction-mode forward pass outputs the reconstructed image $\hat{x}$, and the denoising-mode forward pass outputs the velocity prediction $\hat{\mathbf{v}}$, from which the clean latent is estimated as $\hat{\mathbf{z}}=\mathbf{z}_t-t\hat{\mathbf{v}}$.

\begin{figure}[h]
    \centering
    \includegraphics[width=\linewidth]{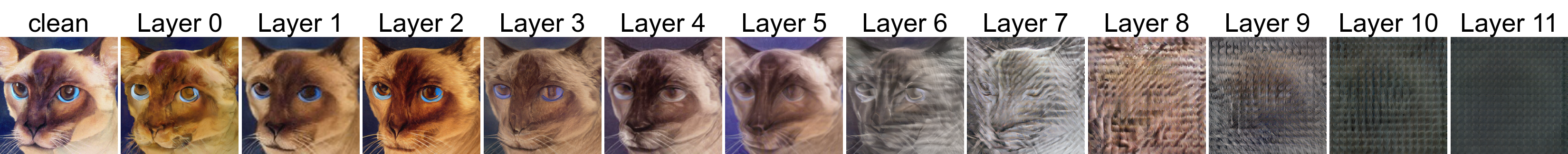}
    \caption{Denoising $\to$ Reconstruction activation patching on an ImageNet validation image. The first image (``clean'') is the unpatched reconstruction $\hat{x}$, and the image labeled Layer~$j$ is the patched reconstruction $\hat{x}^{(j)}$.}
    \label{fig:activation_patching_g2r_full}
\end{figure}

To patch layer $j$, we replace its output in one mode with the recorded output of the same layer in the other mode and let the forward pass continue from there. Each of the 12 layers is patched separately, in two directions (Figure~\ref{fig:activation_patching_schematic}):

\textbf{Denoising $\to$ Reconstruction.} In the reconstruction-mode forward pass, we replace $\mathbf{h}_j$ with $\mathbf{h}'_j(t)$, which gives the patched reconstruction $\hat{x}^{(j)}$. 
Figure~\ref{fig:activation_patching_g2r_full} shows $\hat{x}$ and $\hat{x}^{(0)},\dots,\hat{x}^{(11)}$.

\begin{figure}[h]
    \centering
    \includegraphics[width=\linewidth]{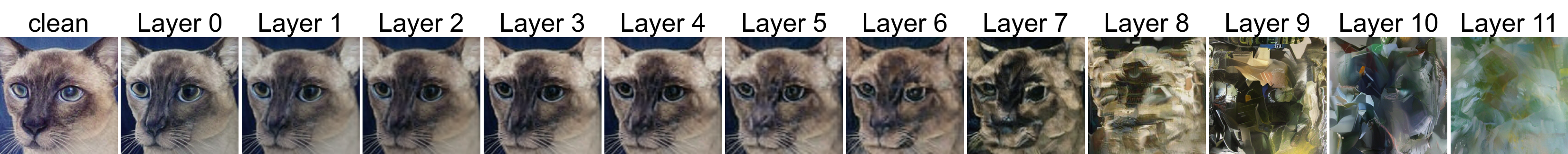}
    \caption{Reconstruction $\to$ Denoising activation patching on the same image as Figure~\ref{fig:activation_patching_g2r_full}. The first image (``clean'') is decoded from the unpatched estimate $\hat{\mathbf{z}}$, and the image labeled Layer~$j$ is decoded from the patched estimate $\hat{\mathbf{z}}^{(j)}$.}
    \label{fig:activation_patching_r2g_full}
\end{figure}

\textbf{Reconstruction $\to$ Denoising.} In the denoising-mode forward pass, we replace $\mathbf{h}'_j(t)$ with $\mathbf{h}_j$, which gives the patched velocity prediction $\hat{\mathbf{v}}^{(j)}$ and the estimate $\hat{\mathbf{z}}^{(j)}=\mathbf{z}_t-t\hat{\mathbf{v}}^{(j)}$. For visualization, each estimate is decoded into an image by DJT in reconstruction mode, without patching. Figure~\ref{fig:activation_patching_r2g_full} shows the images decoded from $\hat{\mathbf{z}}$ and $\hat{\mathbf{z}}^{(0)},\dots,\hat{\mathbf{z}}^{(11)}$. 

\paragraph{The effect of patching grows with depth.} In Denoising $\to$ Reconstruction (Figure~\ref{fig:activation_patching_g2r_full}), patching at early layers preserves the structure of the reconstruction and changes only its colors and textures. As the depth of the patched layer increases, colors desaturate, the image collapses to near-grayscale output with dense regular artifacts, and finally the original content is almost entirely lost. Reconstruction $\to$ Denoising (Figure~\ref{fig:activation_patching_r2g_full}) exhibits the same trend but with a different failure mode: rather than collapsing to grayscale, the decoded image degenerates into colorful abstract patterns bearing no resemblance to the original image. 

\paragraph{Functional compatibility follows representational similarity.} In layers where the two modes are highly similar (Section~\ref{sec:joint_representation_similarity}), patching leaves the overall structure of the output unchanged, so the image remains recognizable. As the similarity decreases, the effect of patching grows and the image becomes increasingly unrecognizable. The shallow layers of the shared backbone thus hold representations that both tasks can use, whereas the deep layers are already task-specific before the heads and specialize differently for each task, as their distinct failure modes suggest.

\section{Limitation}
\label{app:limitation}

\begin{table}[h]
    \caption{Reconstruction performance of RAE and DJT.}
    \label{tab:recon_metrics}
    \centering
    \begin{tabular}{lccc}
        \toprule
        Decoder & rFID$\downarrow$ & PSNR$\uparrow$ & SSIM$\uparrow$ \\
        \midrule
        RAE Dec-B & 0.58 & 19.11 & 0.49 \\
        RAE Dec-XL & 0.49 & 18.86 & 0.48 \\
        DJT-S & 0.77 & 18.09 & 0.45 \\
        DJT-XL & 0.49 & 19.47 & 0.52 \\
        \bottomrule
    \end{tabular}
\end{table}

As shown in Table~\ref{tab:recon_metrics}, the reconstruction metrics of our model, while outperform RAE, are modest compared to those of modern VAEs, but the original RAE decoder exhibits the same limitation. This is due to the use of DINOv2 features as the latent representation: they are highly structured and semantic, but of larger patch size and lack low-level details needed for faithful reconstruction. Specifically, a modern VAE~\citep{LDM} usually uses patch size of $4\times4$ or $8\times8$, tuned with reconstruction objectives, while representational encoders use $14\times14$ or $16\times16$, optimized with semantic-aware objectives. A promising direction is to enrich the latent space with more low-level information. For example, RAEv2~\citep{singhImprovedBaselinesRepresentation2026} combines features from multiple DINOv3~\citep{DINOv3} layers rather than using the output of a single layer. We leave the exploration of such representations to future work.

{
\color{fix}

\section{Distinction from ELF}
\label{distinction}

ELF~\citep{ELF} adopts a DiT-based architecture augmented with an additional linear reconstruction head and multiple inserted context tokens for performance optimization. In contrast, our method only adopts its Bernoulli router, which serves as a common mechanism for minibatch-level sample routing during training. Beyond this routing component, the architectural design of our method differs substantially from that of ELF.

Specifically, our method adopts a \textbf{wide-head transformer} architecture, following the designs of DDT~\citep{DDT} and RAE~\citep{RAE}, which have demonstrated their effectiveness for high-dimensional latent representations. Furthermore, we systematically optimize the task-specific branches along three dimensions: \textbf{where to branch} from the shared backbone, \textbf{how deep} each branch should be, and how to allocate the \textbf{training budget} across branches. To provide practical validation of these design choices, we conduct experiments at the XL scale in Sec.~\ref{sec:design_choices}, demonstrating the effectiveness of our architecture under large-scale settings.

To further clarify the contribution of our architectural choices, we conduct additional ablation experiments. Specifically, we independently replace our backbone with an ELF-style DiT and simplify our task-specific branches to the shallow heads used in ELF. The results are reported in Table~\ref{tab:elf_ablation}.

\begin{table}[t]
    \caption{Ablation results evaluating the effect of the backbone and task-specific branch design.}
    \label{tab:elf_ablation}
    \centering
    \begin{tabular}{lcc}
        \toprule
        Model Variant & 50k gFID & 50k rFID \\
        \midrule
        \textbf{DJT (Ours)} & \textbf{6.13} & \textbf{0.99} \\
        Backbone replaced with ELF-style DiT & 9.84 & 1.17 \\
        Task-specific branches reduced to ELF-style heads & 11.14 & 1.75 \\
        \bottomrule
    \end{tabular}
\end{table}

As shown in Table~\ref{tab:elf_ablation}, both modifications lead to degraded performance, indicating that the wide-head Transformer backbone and the carefully designed task-specific branches are important to the effectiveness of our method. These results further demonstrate that our architecture is well suited to high-dimensional image latents and provides substantial improvements over the corresponding ELF-style design choices.

}

\section{More Samples}
\label{app:samples}

\begin{figure}[h]
    \centering
    \includegraphics[width=\linewidth]{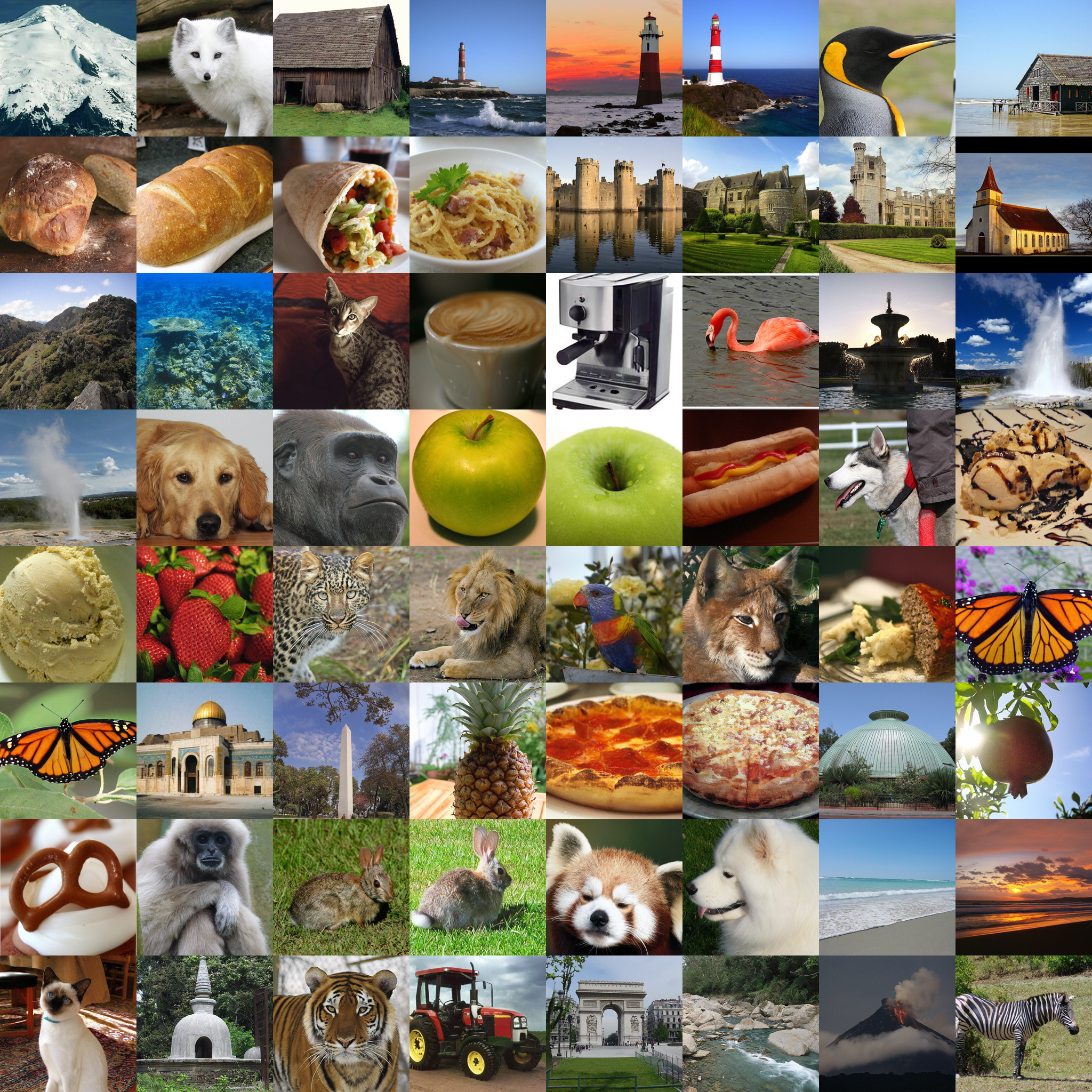}
    \caption{Uncurated generation results of DJT-XL.}
    \label{fig:vis-appe}
\end{figure}

We provide more qualitative samples in Figure~\ref{fig:vis-appe}.

\end{document}